\documentclass[letterpaper]{article} 
\usepackage{aaai2027} 
\usepackage[hyphens]{url} 
\usepackage{graphicx} 
\usepackage{natbib} 
\usepackage{caption} 
\usepackage{algorithm}
\usepackage{algorithmic}
\usepackage{amsmath}
\usepackage{amssymb}
\usepackage{amsthm}
\usepackage{booktabs}
\usepackage{multirow}
\usepackage{makecell}

\usepackage{enumitem}
\usepackage{adjustbox}

\newtheorem{theorem}{Theorem}
\newtheorem{lemma}{Lemma}
\newtheorem{corollary}{Corollary}
\newtheorem{proposition}{Proposition}

\newcommand{\Rrisk}{R}
\newcommand{\cov}{c}
\newcommand{\Aacc}{A}
\newcommand{\nMAE}{\mathrm{nMAE}}
\newcommand{\NOCERT}{\textsc{No\_Certificate}}
\newcommand{\Mcal}{\mathcal{M}}
\newcommand{\Ccert}{\bar{\mathcal{C}}}
\newcommand{\Ebad}{\mathcal{U}_{\rm bad}}

\newcommand{\ncal}{n_{\mathrm{cal}}}
\newcommand{\rhocal}{\rho_{\mathrm{cal}}}

\newcommand{\na}{\textnormal{--}}

\DeclareRobustCommand{\oodmacro}{%
  \textnormal{OOD}\textsubscript{macro}%
}

\newcommand{\viol}[3]{%
  \ensuremath{#1/#2\,[#3]}%
}

\newcommand{\dagviol}[3]{%
  \ensuremath{#1/#2^{\dagger}\,[#3]}%
}

\title{Hidden Confidence: Certified LLM Judgment\\
via Adaptive Representation Search}

\author{
    Yanji He\textsuperscript{\rm 1},
    Tao Zhong\textsuperscript{\rm 2},
    Wei Wang\textsuperscript{\rm 1,3}\corresponding
}
\affiliations{
    \textsuperscript{\rm 1}The Hong Kong University of Science and Technology (Guangzhou), Guangzhou, China\\
    \textsuperscript{\rm 2}University of New South Wales, Sydney, Australia\\
    \textsuperscript{\rm 3}The Hong Kong University of Science and Technology, Hong Kong SAR, China\\
    yhe720@connect.hkust-gz.edu.cn, tao.zhong@unswalumni.com, weiwcs@ust.hk
}

\begin{document}

\maketitle

\begin{abstract}
When a large language model (LLM) grades answers, which
grades can we accept without human review? At similar levels
of confidence, some grades closely match human scores
while others differ sharply. Certified Adaptive
Representation Search (CARS) trains several predictors to
estimate this gap from the frozen model's hidden states.
Each ranks grades by predicted error, smallest first.
Reviewers score one random sample per batch. CARS uses
this audit to test how far down each list it can go while
limiting the average error. It stops at the first failed test
on each list and selects the largest group that passes.
Across five benchmarks, each audit covered 350 source items
(5\%) and all their grades. We set the limit on mean normalized
absolute error to 0.30. The probability that CARS certifies any group
above this limit is at most 0.10.
Over 300 paired in-distribution audits, we measured the share
of unaudited grades we could accept. It averaged 0.152 with
output-token entropy, 0.246 with a fixed hybrid score,
and 0.407 with CARS. The CARS rate was 1.65 times that
of the fixed hybrid and 1.99 times that of flat Bonferroni
correction (0.205). CARS never exceeded the error limit
in these audits.
\end{abstract}

\begin{links}
    \link{Project page}{https://hidden-confidence.github.io/}
\end{links}

\section{Introduction}

Knowing how often a large language model (LLM) makes
mistakes tells us little about which answers to trust. When
only some answers can be checked, a reliable confidence
estimate helps decide which ones get a second look.

In a cascade, a small model can handle routine queries and
defer uncertain ones to a larger model. When an LLM grades
other models' answers, human reviewers can likewise focus
on uncertain grades. In both cases, a confident mistake can
slip through. We focus on LLM judges. How many grades can we
accept while keeping their average distance from human
scores below a chosen limit?

\paragraph{Which grades need review?}
Existing selective judges estimate agreement with humans or the
reliability of a pairwise choice~\citep{jung2025trust,badshah2026scope}.
For example, \citet{badshah2026scope} measure preference entropy
after presenting a response pair in both orders. Agreement
alone cannot distinguish a near miss from a large error.
On a five-point scale,
predicting 1 when the correct score is 5 incurs four times the absolute
error of predicting~4.

\begin{figure}[t]
  \centering
  \includegraphics[width=\columnwidth]{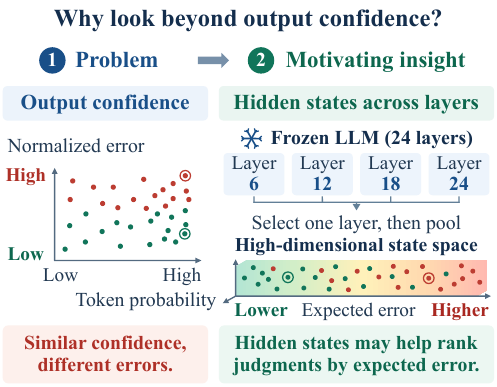}
  \caption{Judgments with similar token probabilities can have different
  normalized errors (left). Pooled hidden states may help rank judgments
  by expected error (right).}
  \label{fig:motivation}
\end{figure}

A judge weighing adjacent grades can have the same entropy,
top probability, and margin as one weighing opposite ends
of the scale. We therefore predict the size of each error.
Let $\phi$ denote the prediction and features, and $d$ the
normalized absolute error. At fixed coverage, accepting the
lowest $\mathbb E[d\mid\phi]$ first minimizes expected loss
(Proposition~\ref{prop:rank}). We estimate expected error
from hidden states (Figure~\ref{fig:motivation}).

\citet{li2026rethinking} show that a lightweight probe can recover
evaluative information from frozen hidden states. Certified
Adaptive Representation Search (CARS) caches these states
in one pass per input. Each combination of representation
$H$, grade predictor $C$, and error score $S$ ranks grades
by predicted error, smallest first.

\paragraph{Where should we stop?}
A judge can rank errors perfectly and still underestimate
them all.

We fit and screen candidates using separate training and validation
labels. For the deployment batch, we sample source items uniformly
without replacement and label every scoring record attached to each
sampled item. On average, 350 items contain about 1,843 records.
Counts vary by draw.

We use one audit to test cutoffs on every list. With many
cutoffs, an unsafe one may look safe by chance. Let $b$
limit mean loss on accepted grades and $\alpha$ bound the
probability of certifying any rule that exceeds it.
For a family $\Mcal$ of $|\Mcal|$ configurations with $L$ cutoffs
each, flat Bonferroni correction splits the error budget among
$T=|\Mcal|L$ tests. Adding cut\-offs raises the minimum
e-value $T/\alpha$ required for every test.

CARS fixes a sequence of cutoffs, or \emph{track}, for each
ranking before the audit. It tests progressively larger groups
from the top of each list, stopping at the first failure.
The tests use
the Waudby-Smith--Ramdas (WSR) betting method for sampling without
replacement~\citep{10.1093/jrsssb/qkad009}. An unsafe rule
can pass only if the first unsafe rule on its track passes.
We can therefore divide the error budget across tracks. The
required e-value $|\Mcal|/\alpha$ stays fixed as we add cutoffs.
Stopping early can leave useful cutoffs untested.

The error allocation follows
Learn-then-Test~\citep{10.1214/24-AOAS1998}. We weight accepted
records equally even when sampling groups.

CARS selects the largest passing group or certifies none.
The guarantee holds even for miscalibrated scores.

Our experiments compare complete scoring
methods at fixed predictions and compare search procedures on the same
candidate family and audit draws. In paired in-distribution
audits, CARS nearly doubled the mean acceptance rate for unaudited
judgments relative to flat Bonferroni correction. Both methods
used the same predictions, thresholds, audit labels, and risk
guarantee.

\section{Related Work}

\paragraph{Selective evaluation.}
An LLM judge's decisions can depend on response order, style, prompting,
and domain
\citep{li-etal-2025-generation,xie2025an,shi-etal-2025-judging,huang-etal-2025-empirical,wang2026trustjudge,NEURIPS2025_160f4846,fiedler2026biasuncertaintyllmasajudgeestimation}.
Selective prediction trades coverage for lower risk on accepted examples
\citep{NIPS2017_4a8423d5}.
\citet{jung2025trust} use simulated annotators to estimate agreement with
humans and calibrate a threshold with binomial bounds.
\citet{badshah2026scope} aggregate preferences from both orderings of
a response pair before computing entropy. Conformal approaches also
provide sets of plausible judgments
\citep{sheng-etal-2025-analyzing,wang-etal-2025-sconu}.
For hallucination detection, Shelmanov and colleagues train dedicated
uncertainty heads. Stacey and colleagues examine how the evaluation
protocol affects claims about the robustness of supervised estimates
\citep{shelmanov2025headpredictheadquestion,stacey2026hiddenfailuresrobustnesssupervised}.
These questions motivate our separate evaluations of prediction quality
and error ranking under distribution shift.

\paragraph{Representations and risk control.}
INSPECTOR trains probes on frozen representations
\citep{li2026rethinking}. Other work estimates and corrects systematic
judge bias \citep{NEURIPS2025_160f4846,lee2026reporting,feng2026noisy}.
Learn-then-Test casts hyperparameter selection as multiple testing
\citep{10.1214/24-AOAS1998}. SCoRE addresses general selective risks
\citep{bai2026conformalselectivepredictiongeneral}, and recent work
studies non-monotone losses
\citep{angelopoulos2026conformalriskcontrolnonmonotonic,aldirawi2026conformalriskcontrolnonmonotone}.
We combine sampling without replacement
\citep{10.1093/jrsssb/qkad009} with e-values
\citep{10.1093/jrsssb/qkae011,10.1214/20-AOS2020} and multiple
testing under dependence \citep{10.1111/rssb.12489}.
For a distributional target, the acceptance probability can itself
be unknown. Here every candidate has already scored every record.
This gives its exact acceptance count and lets us update the loss
required of the remaining population after each draw.

\section{Problem Formulation}
\label{sec:setup}

\paragraph{Deployment model.}
A batch contains $N$ source items (parents). Each parent $a$ contributes
a known set $\mathcal B(a)$ of scoring records, for example one per rubric.
These sets partition the $P$ records in the batch. A frozen backbone
produces a representation $z_i$ for record $i$. A head predicts
$\hat y_i$ and a score $s_i$ estimates unreliability. Both are available
before the audit. For a human label $y_i$ on a scale with width
$w_i=y_{\max,i}-y_{\min,i}>0$, the loss is
\[
 d_i=\frac{|\operatorname{clip}(\hat y_i)-y_i|}{w_i}\in[0,1],
\]
where clipping uses that scale. Binary decisions incur $0$--$1$ loss.

\paragraph{Coverage and risk.}
For a fixed configuration, let $\Aacc_i(\lambda)=\mathbf{1}[s_i\le\lambda]$
and $K=\sum_i\Aacc_i(\lambda)$. For $K>0$ define
\begin{equation}
\cov(\lambda)=\frac{K}{P},\qquad
\Rrisk(\lambda)=\frac{\sum_i \Aacc_i(\lambda)d_i}{K}.
\end{equation}
Coverage is the fraction accepted, known before the audit. Risk is
the mean loss over all accepted records, including audited ones.
We exclude rules with $K=0$ before testing.

\paragraph{From records to audit draws.}
Sampling a parent reveals all its records (Appendix~\ref{app:dataflow}).
For each frozen rule let
$Z_a=\sum_{i\in\mathcal B(a)}\Aacc_i d_i$. One bounded reduction
uses a common positive upper bound $D$ on the number of accepted
records per parent, fixed before sampling. For example, take
$D=\max_a|\mathcal B(a)|$. Set $X_a=Z_a/D$ and $u=bK/(ND)$. Then
\begin{equation}
\label{eq:linearize}
\Rrisk(\lambda)\le b
\quad\Longleftrightarrow\quad
\frac{1}{N}\sum_{a=1}^N X_a\le u.
\end{equation}
The proofs in Appendix~\ref{app:proofs} use this identity, which
preserves record weights even for unequal group sizes.
With one record per parent and $D=1$, $X_i=\Aacc_i d_i$ and
$u=b\,\cov(\lambda)$.

\paragraph{The task.}
For each configuration $m$, freeze a grid $\Lambda_m$ and write
$T=\sum_m|\Lambda_m|$. An audit yields a set $\Ccert$ of certified
pairs. We seek a selection rule $\Psi$ that, whenever this set is nonempty,
returns a pair attaining
\begin{equation}
\label{eq:task}
\max_{(m,\lambda)\in\Ccert}\cov_m(\lambda)
\quad\text{with}\quad
\Pr(\Ccert\ne\varnothing,\ \Rrisk^{(\Psi)}>b)\le\alpha .
\end{equation}
The probability is over the random audit of this fixed batch. The
procedure can also return no rule.

\begin{figure*}[t]
    \centering
    \includegraphics[width=\textwidth]{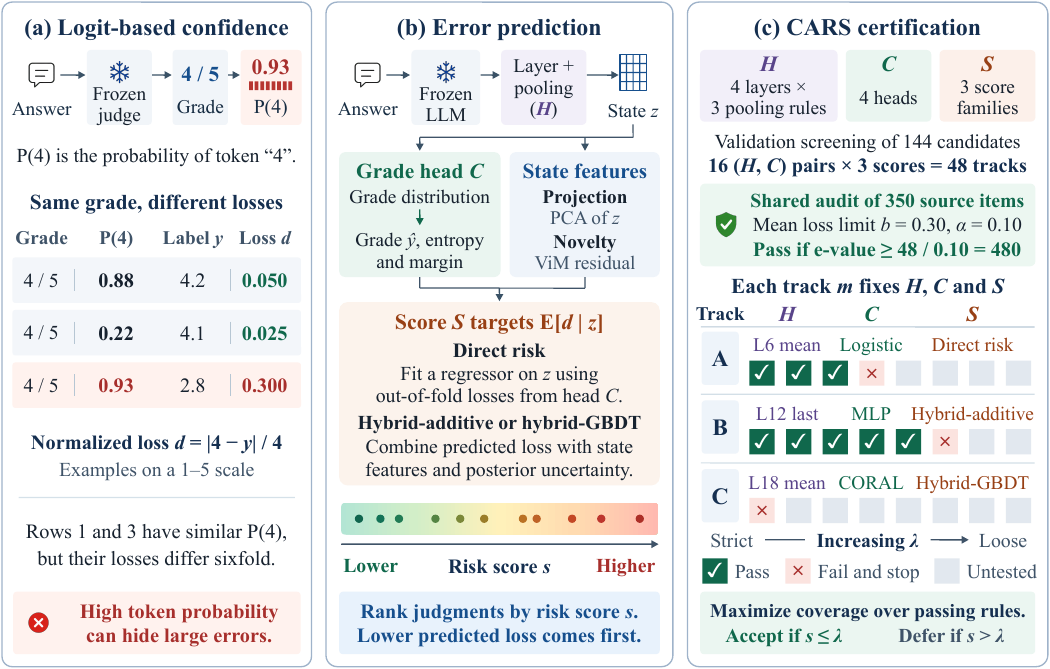}
    \caption{CARS separates grade prediction from error ranking. Training and
    validation fix the candidates and threshold order. Panel (c) shows three
    of the forty-eight tracks, each with eight thresholds. All share one
    audit. Each stops at its first failed test.}
    \label{fig:framework}
\end{figure*}

\section{Method}

Two answers receive the same grade with similar confidence.
Which grade is closer to what a human would give? CARS predicts
this gap from hidden states and ranks judgments by predicted error,
lowest first. One random audit lets us select the largest set
certified to meet the mean loss limit (Appendix~\ref{app:pipeline}).

\subsection{Judge and Confidence Model}

For each record $i$, the prediction head $C$ maps a frozen representation
$z_i$ to a grade distribution (Figure~\ref{fig:framework}(b)).
We use the posterior median for ordinal
grades because it minimizes expected absolute error~\citep{1aa6b708-cbcf-320f-b3f3-298154ee2aeb}.
For binary decisions we use the most probable class.
A lower score $s_i$ from $S$ predicts a smaller loss.
The validity argument (Theorem~\ref{thm:fwer})
allows any head and score fixed before the audit.

\subsection{The Confidence Construction Space}
\label{sec:space}

A configuration $m=(H,C,S)$ specifies the representation, head, and
score used for each dataset. Together the dataset-specific components
form one rule for the pooled batch. The grid in Table~\ref{tab:space} has
$4\times3\times4\times3=144$ combinations before screening. Each input
needs one pass to cache its hidden states. Increasing
the number of tracks changes the cost of fitting and testing candidates
and the evidence required for each test.

\begin{table}[t]
\centering
{\small
\setlength{\tabcolsep}{3.5pt}
\begin{tabular}{@{}llc@{}}
\toprule
\textbf{Axis} & \textbf{Candidates} & \textbf{\#} \\
\midrule
$H$ layer   & rel.\ depth $\{.25,.50,.75,1.0\}$ & 4 \\
$H$ pooling & mean / last / mean+max & 3 \\
$C$ head    & logistic / ordinal (CORAL) / MLP / SVM+Platt & 4 \\
$S$ score   & direct-risk / \textbf{hybrid-add.} / hybrid-GBDT & 3 \\
\bottomrule
\end{tabular}
}
\caption{Candidate choices before screening. The reference search retains
16 representation--head pairs, each with all three score families.}
\label{tab:space}
\end{table}

\paragraph{Representations ($H$).}
Following INSPECTOR~\citep{li2026rethinking}, we probe intermediate
and final layers. For a backbone with $L_B$ blocks, relative depth $q$
selects layer $\lceil qL_B\rceil$ (Appendix~\ref{app:candidates},
Table~\ref{tab:resolved-layer-search-space}). We pool by the mean, the last token,
or the concatenated mean and maximum. The head and score use the same $z_i$.

\paragraph{Prediction heads ($C$).}
We compare logistic regression, ordinal CORAL~\citep{CAO2020325},
a shallow multilayer perceptron, and a support vector machine with
Platt scaling~\citep{cortes1995svm}. We fit heads to the empirical
training distribution.

\paragraph{Unreliability scores ($S$).}
Each representation--head pair uses three score families: direct risk,
hybrid-additive, and hybrid-GBDT. The hybrids also use two signals that
serve as baselines but are not searched as score families.

\textit{Posterior uncertainty.} Entropy, margin, and expected absolute
deviation summarize the head's grade distribution. The fixed
expected-deviation baseline uses the complete grade distribution.

\textit{Novelty (ViM).} The distance
$v(x)=\lVert(I-UU^{\!\top})(z-\mu)\rVert_2$~\citep{wang2022vim}
measures the residual outside the principal subspace $U$ of training
features centered at $\mu$.

\textit{(i) Direct risk.} A regressor estimates $\mathbb E[d\mid z]$
from out-of-fold (OOF) prediction errors.

\textit{(ii) Hybrid-additive.} We combine a projection of $z$ with
novelty, posterior uncertainty, and OOF error predictions $h_j$,
\begin{equation}
s_m(x)=\sigma\!\Big[\beta_0+\beta_z^{\!\top}\mathrm{PCA}(z)+\textstyle\sum_j f_j(h_j)\Big],
\end{equation}
where $\sigma$ is the sigmoid and $f_j$ are monotone splines. Squared
loss targets the conditional mean error~\citep{Gneiting01032007}
that determines the optimal ranking (Proposition~\ref{prop:rank}).
Nested five-fold cross-fitting~\citep{10.1111/ectj.12097} keeps each
parent's records together. The outer folds produce held-out errors.
The inner folds construct risk features without using a record's own label.

\textit{(iii) Hybrid-GBDT.} We fit gradient-boosted trees~\citep{10.1214/aos/1013203451}
to the same features to model their interactions.

\subsection{Search Objective}
\label{sec:search}

Let $\Ccert_m$ contain the thresholds that pass on track $m$ for
a random audit. We evaluate the track by its expected maximum certified
coverage, counting a failure as zero,
\begin{equation}
\label{eq:J}
 J(m)=\mathbb E\!\left[
 \max\left(\{0\}\cup\{\cov_m(\lambda):\lambda\in\Ccert_m\}\right)\right].
\end{equation}
A useful score ranks large errors late enough that a broad acceptance
set can pass the test. We use training and validation data to screen
candidates before drawing the target audit. At deployment we maximize
the observed coverage of certified rules (Algorithm~\ref{alg:cert}).
The realized maximum on one draw can differ from the best track's
expected coverage.

\paragraph{Design-phase isolation.}
Relative to the best single-layer baseline we require validation
$\Delta\nMAE\le0.01$ and a change in quadratic-weighted kappa of
at least $-0.02$. At most 16 pairs $(H,C)$ survive the reference
screen. Three score families per pair give at most 48 tracks.
Appendix~\ref{app:robustness} compares alternative gates
(Table~\ref{tab:gate-sensitivity}) and random screening
(Table~\ref{tab:random80}).
The family-size experiment sets its own cap.
We fix an audit fraction $\rhocal$ and draw
$\ncal=\lceil\rhocal N\rceil$ parents by ordered simple random sampling
without replacement (SRSWOR). Every track uses that same sample.

\subsection{Certification and Selection}
\label{sec:certify}

\begin{algorithm}[t]
\caption{CARS with one shared audit}
\label{alg:cert}
\begin{algorithmic}[1]
\STATE Freeze $\Mcal$, ordered grids $\Lambda_m$, $b$, $\alpha$, and $\rhocal$
\STATE Draw $\ncal=\lceil\rhocal N\rceil$ parents by ordered SRSWOR
\STATE Reveal their records in draw order
\STATE $\eta\leftarrow\alpha/|\Mcal|$, \quad $\Ccert\leftarrow\varnothing$
\FORALL{$m\in\Mcal$}
  \FORALL{$\lambda\in\Lambda_m$ with $K>0$, strict to loose}
    \STATE Compute $E_{m,\lambda}$ by Eq.~(\ref{eq:wsr})
    \IF{$E_{m,\lambda}<1/\eta$}
      \STATE \textbf{break}
    \ENDIF
    \STATE $\Ccert\leftarrow\Ccert\cup\{(m,\lambda)\}$
  \ENDFOR
\ENDFOR
\IF{$\Ccert=\varnothing$}
  \STATE \textbf{return} \NOCERT
\ENDIF
\STATE \textbf{return} $\arg\max_{(m,\lambda)\in\Ccert}\cov_m(\lambda)$
\end{algorithmic}
\end{algorithm}

\paragraph{E-value construction.}
For each eligible pair, Eq.~(\ref{eq:linearize}) gives the null
$H_{m,\lambda}:\mu_m(\lambda)\ge u$, where $\mu_m(\lambda)$ is
the population mean of the bounded audit variables $X_a$.
Write $\pi_t$ for the $t$th sampled parent and
$S_{t-1}=\sum_{k<t}X_{\pi_k}$. The required remaining mean and
terminal e-value are
\begin{equation}
\label{eq:wsr}
\begin{aligned}
q_t&=\operatorname{clip}_{[0,1]}\!\left(\frac{Nu-S_{t-1}}{N-t+1}\right),\\
E_{m,\lambda}&=\prod_{t=1}^{\ncal}\big[1+\kappa_t(q_t-X_{\pi_t})\big],
\end{aligned}
\end{equation}
where the adaptive bet $\kappa_t\in[0,1/(1-q_t)]$ depends only on the
first $t-1$ draws.
The remaining population must supply at least $Nu-S_{t-1}$
total loss under the null. When the previous sample mean is below
$u$, the required remaining mean can exceed $u$. This increases
the next betting factor relative to using a constant $u$ at the same
bet size. The effect depends on the sampling fraction and the observed losses.

\paragraph{Track-wise allocation.}
Within a track we test thresholds in increasing order and stop at
the first failure. Each test requires $E_{m,\lambda}\ge|\Mcal|/\alpha$.
With 48 tracks, 8 thresholds each, and $\alpha=0.10$, the cutoff is
480. Flat correction tests all 384 pairs at a cutoff of 3,840.
This factor of 8 describes the evidence threshold. The effect on
coverage depends on how far each track advances.

\paragraph{Selection.}
Returning an over-budget rule requires at least one such rule to have
passed, so selection preserves the family-wise bound
(Corollary~\ref{cor:select}). \NOCERT{} means that no positive-coverage
rule passed the procedure. Some untested rules may still be safe.

\paragraph{Threshold grids.}
We take the 10th through 80th percentiles of training scores at ten
percentage point intervals. We merge duplicate
thresholds and freeze the order before the audit (Table~\ref{tab:threshold-grid-spec}).
All ties at a threshold
are accepted. The unlabeled batch determines which rules have $K=0$.
We skip them without testing or stopping the track.

\section{Guarantee}
\label{sec:theory}

We condition on the fixed batch and all design data.
(A1) Each parent contributes a bounded $X_a\in[0,1]$ for each pair.
(A2) The audit is an ordered SRSWOR of parents from that batch.
(A3) Before sampling we fix the family, grids, testing order, loss
normalization, $b$, $\alpha$, and $\ncal=\lceil\rhocal N\rceil$.
(A4) We use the nonnegative factors in Eq.~(\ref{eq:wsr}) with an adaptive bet
$\kappa_t\in[0,1/(1-q_t)]$ that depends only on the first $t-1$ draws.
Appendix~\ref{app:proofs} gives the proofs of
Lemmas~\ref{lem:evalue}--\ref{lem:fixseq}, Theorem~\ref{thm:fwer},
Corollary~\ref{cor:select}, and
Propositions~\ref{prop:rank}--\ref{prop:mixture}.

\begin{lemma}[Capital is an e-value]
\label{lem:evalue}
Under (A1)--(A4), if $H_{m,\lambda}$ holds, then
$\mathbb{E}[E_{m,\lambda}]\le 1$.
\end{lemma}

\noindent
The filtration
$\mathcal F_{t-1}=\sigma\!\big((\pi_1,X_{\pi_1}),\ldots,(\pi_{t-1},X_{\pi_{t-1}})\big)$
includes both drawn identities and observed losses. Under ordered SRSWOR
the conditional mean of the next draw equals the remaining-population mean,
so $q_t$ and $\kappa_t$ are $\mathcal F_{t-1}$-measurable and each betting
factor has conditional expectation $\le 1$ under the null.

\begin{lemma}[Fixed-sequence validity]
\label{lem:fixseq}
Under (A1)--(A4), with one track per configuration, budget
$\eta=\alpha/\lvert\Mcal\rvert$, and testing in pre-registered order
stopping at the first failure,
\[
\Pr\bigl(\exists(m,\lambda)\in\Ebad\cap\Ccert\bigr)\le\alpha,
\]
where
$\Ebad=\{(m,\lambda): K>0,\ \Rrisk^{(m)}(\lambda)>b\}$.
\end{lemma}

\noindent
To certify any bad rule on a track, the procedure must pass the
earliest over-budget rule on that track, an event with probability $\le\eta$ by
Markov's inequality. A union bound over $\lvert\Mcal\rvert$ tracks gives $\alpha$.
No monotonicity of risk along a track is required.

\begin{theorem}[Family-wise validity]
\label{thm:fwer}
Under (A1)--(A4), Alg.~\ref{alg:cert} satisfies
\[
\Pr\bigl(
  \exists(m,\lambda)\in\Ccert:
  \Rrisk^{(m)}(\lambda)>b
\bigr)
\le\alpha.
\]
\end{theorem}

\begin{corollary}[Selection is legitimate]
\label{cor:select}
Let $\Psi$ return any element of a non-empty $\Ccert$, possibly
label-dependent, randomized, or adversarial. Then
\[
\Pr\bigl(
  \Ccert\ne\varnothing
  \wedge
  \Rrisk^{(\Psi)}>b
\bigr)
\le\alpha.
\]
\end{corollary}

\begin{table*}[t]
  \centering
  {\small
  \setlength{\tabcolsep}{2.5pt}
  \begin{tabular}{@{}l *{8}{c} c@{}}
    \toprule
    \multirow{2}{*}{\textbf{Method}}
     & \multicolumn{2}{c}{\textbf{Accept Rate} $\uparrow$}
     & \multicolumn{2}{c}{\textbf{nMAE} $\downarrow$}
     & \multicolumn{2}{c}{\textbf{Spearman} $\uparrow$}
     & \multicolumn{2}{c}{\textbf{Weighted F1} $\uparrow$}
     & \textbf{ID Viol. [95\% CI]} \\
    \cmidrule(lr){2-3}
    \cmidrule(lr){4-5}
    \cmidrule(lr){6-7}
    \cmidrule(lr){8-9}
    \cmidrule(l){10-10}
     & \textbf{ID} & \textbf{\oodmacro}
     & \textbf{ID} & \textbf{\oodmacro}
     & \textbf{ID} & \textbf{\oodmacro}
     & \textbf{ID} & \textbf{\oodmacro}
     & \\
    \midrule
    \multicolumn{10}{@{}l}{\textbf{A. Full-Population Judge Quality}} \\
    \addlinespace[2pt]
    Direct Judge
     & \na & \na & 0.325 & 0.368 & 0.453 & 0.364 & 0.456 & 0.396 & \na \\
    Representation Probe
     & \na & \na & 0.313 & 0.351 & 0.475 & 0.399 & 0.472 & 0.420 & \na \\
    \makecell[l]{LoRA Judge (non-frozen ref.)}
     & \na & \na & \textbf{0.304} & \textbf{0.334} & \textbf{0.497} & \textbf{0.428} & \textbf{0.489} & \textbf{0.445} & \na \\
    \midrule
    \multicolumn{10}{@{}l}{\textbf{B. Confidence Signal Comparison}} \\
    \addlinespace[2pt]
    \makecell[l]{Verbalized Confidence (prompt)}
     & 0.286 & 0.225 & 0.261 & 0.303 & 0.556 & 0.469 & 0.534 & 0.478
     & \dagviol{85}{300}{0.233,0.338} \\
    \makecell[l]{Predictive Entropy (logit)}
     & 0.316 & 0.247 & 0.243 & 0.269 & 0.472 & 0.383 & 0.557 & 0.516
     & \dagviol{69}{300}{0.184,0.282} \\
    \makecell[l]{ViM~\citep{wang2022vim} (novelty)}
     & 0.251 & 0.188 & 0.274 & 0.312 & 0.519 & 0.428 & 0.503 & 0.441
     & \dagviol{104}{300}{0.293,0.403} \\
    \makecell[l]{Direct-Risk Head (learned)}
     & 0.344 & 0.274 & 0.218 & 0.252 & \textbf{0.604} & 0.521 & 0.608 & 0.548
     & \dagviol{55}{300}{0.141,0.232} \\
    \makecell[l]{\textbf{Hybrid Novelty--Difficulty}}
     & \textbf{0.378} & \textbf{0.306} & \textbf{0.190} & \textbf{0.226} & 0.599 & \textbf{0.545} & \textbf{0.663} & \textbf{0.604}
     & \dagviol{46}{300}{0.114,0.199} \\
    \midrule
    \multicolumn{10}{@{}l}{\textbf{C. Fixed-Configuration Risk Control}} \\
    \addlinespace[2pt]
    \makecell[l]{Pred.\ Entropy (logit) + WSR}
     & 0.152 & 0.108 & 0.198 & 0.240 & 0.490 & 0.400 & 0.572 & 0.525
     & \viol{0}{300}{0.000,0.012} \\
    \makecell[l]{SCoRE-SDR + Fixed Hybrid}
     & 0.292 & 0.219 & 0.185 & 0.222 & 0.600 & 0.509 & 0.679 & 0.618
     & \viol{24}{300}{0.052,0.117} \\
    Fixed Hybrid + Serfling-FST
     & 0.214 & 0.156 & 0.164 & 0.198 & 0.621 & 0.527 & 0.711 & 0.649
     & \viol{0}{300}{0.000,0.012} \\
    Fixed Hybrid + WSR
     & 0.246 & 0.181 & 0.176 & 0.211 & 0.610 & 0.518 & 0.693 & 0.635
     & \viol{0}{300}{0.000,0.012} \\
    \midrule
    \multicolumn{10}{@{}l}{\textbf{D. Configuration-Family Search and Certification}} \\
    \addlinespace[2pt]
    Na\"ive Joint Empirical Search
     & 0.459 & 0.365 & 0.168 & 0.206 & 0.647 & 0.561 & 0.723 & 0.661
     & \viol{10}{300}{0.016,0.060} \\
    \makecell[l]{Flat $(m,\lambda)$-Wise e-Bonf.\,+\,WSR}
     & 0.205 & 0.151 & 0.171 & 0.205 & 0.557 & 0.533 & 0.651 & 0.570
     & \viol{0}{300}{0.000,0.012} \\
    Validation Champion + WSR
     & 0.302 & 0.228 & 0.187 & 0.207 & 0.592 & 0.497 & 0.672 & 0.612
     & \viol{0}{300}{0.000,0.012} \\
    \makecell[l]{Posterior Exp.\ Deviation + WSR}
     & 0.268 & 0.198 & 0.198 & 0.241 & 0.582 & 0.487 & 0.658 & 0.598
     & \viol{0}{300}{0.000,0.012} \\
    \makecell[l]{Occam-Wt.\ e-Bonferroni + WSR}
     & 0.298 & 0.241 & 0.181 & 0.216 & 0.547 & 0.483 & 0.684 & 0.624
     & \viol{0}{300}{0.000,0.012} \\
    \makecell[l]{Valid.-Wt.\ e-Bonferroni + WSR}
     & 0.331 & 0.263 & 0.197 & 0.235 & 0.605 & 0.547 & 0.654 & 0.599
     & \viol{0}{300}{0.000,0.012} \\
    \textbf{CARS (Ours)}
     & \textbf{0.407} & \textbf{0.311} & \textbf{0.145} & \textbf{0.181} & \textbf{0.663} & \textbf{0.581} & \textbf{0.748} & \textbf{0.687}
     & \viol{0}{300}{0.000,0.012} \\
    \makecell[l]{Within-Family Oracle + WSR}
     & 0.438 & 0.348 & 0.128 & 0.162 & 0.684 & 0.603 & 0.786 & 0.726
     & \viol{0}{300}{0.000,0.012} \\
    \bottomrule
  \end{tabular}
  }
  \caption{Results over 300 paired audits. ID Viol.\ counts rules exceeding
  $b=0.30$ in pooled loss over all accepted ID records, including audited
  records and binary RuVerBench errors. Brackets give two-sided 95\%
  Clopper--Pearson intervals. $\dagger$ marks lower bounds above
  $\alpha=0.10$. ID acceptance averages the fraction of unaudited records
  accepted, counting failures as zero. Quality metrics weight the four ordinal
  datasets equally (Macro-4). \oodmacro{} averages three shifts with
  the ID rule fixed. Bold marks the best values in Blocks~A, B, and D,
  excluding Na\"ive search (no family-wise guarantee) and the post hoc oracle.}
  \label{tab:selective-llm-scoring}
\end{table*}

\noindent
Lemma~\ref{lem:fixseq} bounds the chance that the set contains
any unsafe rule. Theorem~\ref{thm:fwer} and Corollary~\ref{cor:select}
therefore use the family-wise argument of Learn-then-Test
\citep{10.1214/24-AOAS1998}. The bound is unconditional over audits.
It does not bound the probability of error conditional on returning
a rule. The following properties concern ranking and power.

\begin{proposition}[Optimal ranking statistic]
\label{prop:rank}
Among rules using the same information $\phi$ at a fixed positive
coverage, accepting the lowest values of
$g^\star(\phi)=\mathbb E[d\mid\phi]$ minimizes expected accepted loss,
allowing randomization at a tie. For binary loss this statistic is
the conditional probability \mbox{of error}.
\end{proposition}

\noindent
For an ordinal prediction $\hat y$ on a scale of width $w$, both known
given $\phi$, the conditional label distribution gives
\[
 g^\star(\phi)=\frac{1}{w}\sum_k \Pr(Y=k\mid\phi)|k-\hat y|.
\]
The distance factor explains why concentrating on the probability of
an exact match can misorder predictions. Both the posterior and the
direct-risk score estimate this target. Their accuracy can vary with
the batch.

\begin{proposition}[Early stopping]
\label{prop:earlystop}
If increasing score orders records by nondecreasing realized loss,
the positive-coverage thresholds with risk at most $b$ form a prefix.
A finite audit can fail to certify an early member even when a later
member would pass. Lemma~\ref{lem:fixseq} holds for either outcome,
regardless of the ranking.
\end{proposition}

\begin{proposition}[Mixtures and selection]
\label{prop:mixture}
For fixed nonnegative weights summing to one,
$\sum_m w_m E_{m,\lambda}$ is an e-value under the intersection of the
individual nulls. Rejecting the intersection alone does not identify
which configuration is safe to deploy.
\end{proposition}

\section{Experiments}
\label{sec:experiments}

\paragraph{Data and audit.}
We split approximately 35,000 source items from LongJudgeBench
\citep{chen2026benchmarkingllmasajudgelongformoutput}, RuVerBench
\citep{peng2026llmasajudgereliablyverifyrubrics}, FLASK
\citep{ye2023flask}, BiGGen-Bench \citep{kim-etal-2025-biggen}, and
Prometheus Feedback Collection \citep{kim2024prometheus}
into training, validation, and target sets (60/20/20\%). The pooled
in-distribution (ID) target has approximately 7,000 parents and 36,866 scoring records
(Appendix~\ref{app:setup}, Tables~\ref{tab:count-reconciliation}--\ref{tab:ood-split-manifest}).

\paragraph{Setup.}
We use Qwen3.5-2B-Instruct \citep{qwen2026qwen35} with a frozen
backbone and a representation probe \citep{li2026rethinking}.
LoRA \citep{hu2022lora} provides a fine-tuned comparison (Table~\ref{tab:baselines}).
We draw a random audit without replacement \citep{10.1093/jrsssb/qkad009}
of 350 parents per repetition. Across 300 paired draws, the batch
and fitted models stay fixed. The reference risk limit is $b=0.30$
and the error level is $\alpha=0.10$ (Appendix~\ref{app:reproducibility},
Table~\ref{tab:hyperparams}). CARS, Flat, and the weighted searches
share 48 candidates, 8 thresholds per candidate, and the same audit
within each repetition. The training and validation labels used to
choose these candidates are separate from the audit budget.

\paragraph{Evaluation.}
The full-batch coverage used for selection includes audited records.
The ID acceptance rate measures how much of the unaudited workload
the judge handles. On those records,
we compute normalized mean absolute error (nMAE), Spearman correlation,
and weighted F1 on all predictions in Block~A and accepted predictions
in Blocks~B--D. We count a violation only when a returned rule exceeds
the pooled risk limit. The Macro-4 errors of 0.313 for the probe and
0.145 for CARS do not measure that pooled risk.

\subsection{Main Results}

\paragraph{Prediction and acceptance.}
Table~\ref{tab:selective-llm-scoring} separates prediction quality from
selection. The frozen probe has lower ID nMAE than the direct judge
(0.313 versus 0.325), while LoRA reaches 0.304. With empirical
thresholds in Block~B, the number of ID violations ranges from 46 for
the hybrid to 104 for ViM. The lower confidence bound exceeds 0.10
for all five methods.

\paragraph{What changes at fixed predictions?}
Both WSR rows in Block~C use the same probe predictions and
without-replacement betting test. The acceptance rate rises from
0.152 for output-token entropy to 0.246 for Fixed Hybrid, a relative
gain of 62\%. Hybrid also uses novelty and supervised error features,
so this comparison changes the entire scoring method. Expected
deviation from the representation head's posterior (Block~D) reaches 0.268.
A matched comparison with a recalibrated output-token posterior
remains open. With the hybrid held fixed, Serfling-FST reaches 0.214.
Figures~\ref{fig:risk-coverage} and~\ref{fig:score-quality} compare risk and ranking quality.
Appendix~\ref{app:confound} examines the role of task format.

\begin{figure}[t]
    \centering
    \includegraphics[width=\columnwidth]{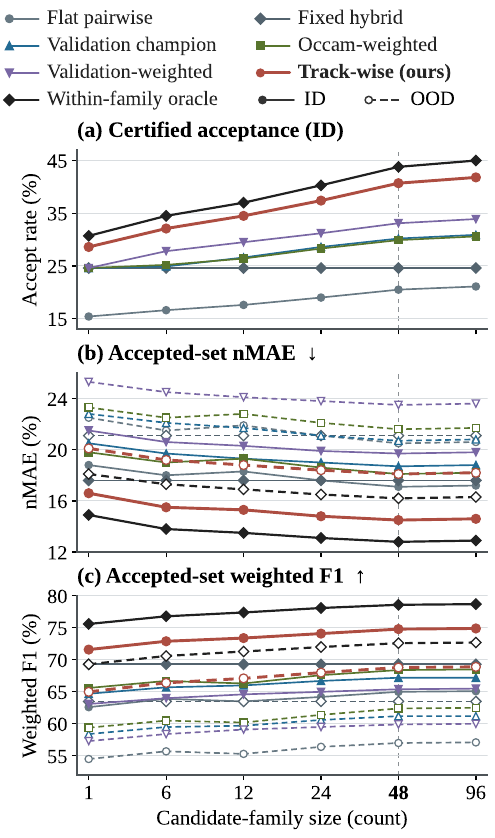}
    \caption{ID acceptance (a), accepted-set nMAE (b), and
    weighted F1 (c) by family size. Track-wise denotes CARS.
    The six sizes are equally spaced for display.}
    \label{fig:candidate-risk}
\end{figure}

\paragraph{What does search add?}
CARS accepts 0.407 of the ID remainder, compared with 0.205 for Flat
and 0.331 for validation weighting. The latter gap is 7.6 percentage points
(Appendix~\ref{app:additional}, Table~\ref{tab:paired-id-rate-summary}).
The post hoc oracle reaches 0.438 using target labels
(Table~\ref{tab:signal-search-decomposition}). Na\"ive empirical search
accepts more than CARS (0.459) and exceeds the risk limit in 10 of 300 audits
(3.3\%). This frequency
is below 10\% on this batch. The procedure offers no family-wise bound
for a new batch. CARS had 0 violations in 300 ID audits.
Appendix~\ref{app:validity-sim} reports a separate simulation at the risk boundary.

\paragraph{Comparison targets.}
SCOPE~\citep{badshah2026scope} controls pairwise decision error under
exchangeability, and ToE~\citep{jung2025trust} targets disagreement
with humans. Our comparisons use the continuous-loss method
SCoRE-SDR~\citep{bai2026conformalselectivepredictiongeneral} through
its native interface (Appendix~\ref{app:score-violation}).
Its observed violation interval spans $\alpha$
(Table~\ref{tab:selective-llm-scoring}).

\paragraph{Search cost.}
As the family grows from 1 to 96 configurations, mean ID acceptance rises
from 0.29 to 0.42 for CARS and from 0.15 to 0.21 for Flat
(Flat pairwise in Figure~\ref{fig:candidate-risk}(a)).
At 48 tracks (vertical line), CARS returned a rule in 300/300
audits and Flat in 224/300. On one A100, extracting representations
took 2.10 hours. Fitting the heads and scores on CPU took 1.88 hours.
Certification took 0.058 hours for 300 draws, about 0.70 seconds per
draw (Table~\ref{tab:compute} and Figure~\ref{fig:runtime-scaling}).

\begin{table}[t]
\centering
\begingroup
\setlength{\tabcolsep}{3pt}

\begin{tabular}{@{}lrrrrrr@{}}
\toprule
 & \multicolumn{2}{c}{nMAE $\downarrow$}
 & \multicolumn{2}{c}{Spearman $\uparrow$}
 & \multicolumn{2}{c}{Weighted F1 $\uparrow$} \\
\cmidrule(lr){2-3}
\cmidrule(lr){4-5}
\cmidrule(lr){6-7}
Setting & ID & OOD & ID & OOD & ID & OOD \\
\midrule

\multicolumn{7}{@{}l}{\textbf{A\quad Backbone robustness}} \\
\addlinespace[1pt]
Qwen 0.8B & 0.164 & 0.219 & 0.631 & 0.538 & 0.721 & 0.646 \\
\textbf{Qwen 2B} & 0.145 & 0.181 & 0.663 & 0.581 & 0.748 & 0.687 \\
Qwen 4B   & 0.128 & 0.158 & 0.688 & 0.607 & 0.778 & 0.714 \\
Llama 1B  & 0.173 & 0.224 & 0.616 & 0.531 & 0.704 & 0.633 \\
Llama 3B  & 0.138 & 0.169 & 0.674 & 0.594 & 0.759 & 0.699 \\
Gemma 1B  & 0.177 & 0.218 & 0.610 & 0.526 & 0.699 & 0.637 \\
Gemma 4B  & 0.131 & 0.166 & 0.683 & 0.601 & 0.771 & 0.708 \\

\midrule
\multicolumn{7}{@{}l}{\textbf{B\quad Calibration size (\%)}} \\
\addlinespace[1pt]
1\%  & 0.136 & 0.172 & 0.680 & 0.597 & 0.768 & 0.706 \\
2\%  & 0.132 & 0.176 & 0.677 & 0.589 & 0.762 & 0.711 \\
3\%  & 0.142 & 0.177 & 0.669 & 0.584 & 0.755 & 0.695 \\
\textbf{5\%} & 0.145 & 0.181 & 0.663 & 0.581 & 0.748 & 0.687 \\
10\% & 0.151 & 0.186 & 0.659 & 0.572 & 0.741 & 0.681 \\
15\% & 0.149 & 0.194 & 0.653 & 0.566 & 0.735 & 0.674 \\

\midrule
\multicolumn{7}{@{}l}{\textbf{C\quad Risk budget, $b$}} \\
\addlinespace[1pt]
0.200 & 0.127 & 0.184 & 0.695 & 0.608 & 0.786 & 0.724 \\
0.250 & 0.150 & 0.236 & 0.676 & 0.586 & 0.762 & 0.698 \\
\textbf{0.300} & 0.145 & 0.181 & 0.663 & 0.581 & 0.748 & 0.687 \\
0.350 & 0.218 & 0.331 & 0.642 & 0.553 & 0.714 & 0.647 \\
0.400 & 0.288 & 0.387 & 0.618 & 0.528 & 0.681 & 0.614 \\

\midrule
\multicolumn{7}{@{}l}{\textbf{D\quad Significance level, $\alpha$}} \\
\addlinespace[1pt]
0.010 & 0.110 & 0.136 & 0.701 & 0.622 & 0.791 & 0.731 \\
0.025 & 0.122 & 0.152 & 0.689 & 0.608 & 0.778 & 0.714 \\
0.050 & 0.133 & 0.165 & 0.678 & 0.595 & 0.762 & 0.700 \\
\textbf{0.100} & 0.145 & 0.181 & 0.663 & 0.581 & 0.748 & 0.687 \\
0.200 & 0.161 & 0.201 & 0.647 & 0.562 & 0.719 & 0.653 \\

\bottomrule
\end{tabular}
\endgroup
\caption{Backbone robustness and hyperparameter sensitivity
on the accepted set. Bold indicates the reference setting in each block.
OOD columns average results across domain, task, and joint shifts.
Lower nMAE and higher Spearman correlation and weighted F1 are better.}
\label{tab:robustness-sensitivity}
\end{table}

\subsection{Sensitivity and Ablations}

\paragraph{Label and risk budgets.}
Table~\ref{tab:robustness-sensitivity} reports accepted-set quality
across backbones, calibration sizes, $b$, and $\alpha$.
Across seven backbones, ID acceptance ranged from 0.325 to 0.446,
with 0/300 ID violations each (Appendix~\ref{app:backbones},
Table~\ref{tab:backbones-full}).
In the $b$ and $\alpha$ sweeps (Appendix~\ref{app:rhocal-grid},
Figure~\ref{fig:b-alpha-grid}), CARS records 0.214 acceptance and
267/300 successes at $b=0.20$, 298/300 successes at $b=0.30$ and
$\alpha=0.05$, and no ID violations.
The 5\% audit was a design choice.

\paragraph{Transfer to a new batch.}
We apply the ID rule unchanged to new domains, tasks, or both
(Appendix~\ref{app:ood-diag}). Mean out-of-distribution (OOD)
acceptance falls to 0.311. Under joint shift, pooled risk exceeds $b$
in 61 of 300 draws (Tables~\ref{tab:ood-full} and~\ref{tab:ood-shift-summary}).
To certify a new batch, (A2)
requires a sample from that batch, with candidates and order fixed
beforehand (A3). Reselection on that sample can yield a different rule.

\paragraph{Which components does the search favor?}
The pooled ID search chose hybrid-additive most often
(245/300 draws, Table~\ref{tab:mstar}). The example joint rule in
Table~\ref{tab:dataset-selected-configs} used direct risk for RuVerBench,
hybrid-GBDT for BiGGen-Bench, and \mbox{hybrid-additive} for the other three
datasets. Appendix~\ref{app:confidence-score-ablation} compares scores
(Table~\ref{tab:confidence-score-ablation}). In a separate fusion ablation,
cross-fitting raised acceptance from 0.120 to 0.135
(Table~\ref{tab:fusion-crossfit-ablation}).
At fixed pooling and head, the middle layer gave positive coverage on
4.2 of five datasets on average, compared with 2.4 for the final layer
(Appendix~\ref{app:repr-ablation}, Tables~\ref{tab:layer-pooling} and~\ref{tab:c4-maps}).
These are observations about the configurations tested here.

\begingroup
\widowpenalty=10000
\section{Limitations}

Each certificate concerns a single fixed batch. Our paired comparisons
measure variation from resampling the audit with the judge and batch held
fixed. They leave open how much recalibrating a token posterior could
improve acceptance. The reported rates also exclude the cost of
auditing. With 0.407 of unaudited records accepted, humans still review
the remaining 0.593 in addition to labeling all \mbox{sampled records}.

\section{Conclusion}

A single random audit can support selection across judges and
thresholds when the candidates and testing order are fixed in advance.
CARS accepted 40.7\% of unaudited records on the reference batch,
7.6 percentage points more than validation-weighted testing on the
same family. The order of testing matters for power. Even a well-ranked
track can stop at a safe threshold when the audit provides too little
evidence to proceed.

\par
\endgroup

\section*{Acknowledgments}
This work is supported by Advanced Materials-National Science and Technology
Major Project (Grant No.~2025ZD0620100), National Key R\&D Program of China
(No.~2024YFA1012700), and Guangdong Provincial Key Lab of Integrated
Communication, Sensing and Computation for Ubiquitous Internet of Things
(No.~2023B1212010007).

\bibliography{refs}

\onecolumn
\section*{Guide to the Appendices}
\begingroup
\newcommand{\guidepart}[3]{%
  \textbf{\ref{app:#1}} & \textbf{#2} & #3 & \textbf{\pageref{app:#1}} \\}
\newcommand{\guideitem}[3]{%
  \ref{app:#1} & #2 & #3 & \pageref{app:#1} \\}
\renewcommand{\arraystretch}{1.12}
\noindent%
\begin{tabular*}{\textwidth}{@{\extracolsep{\fill}}lllr@{}}
\toprule
\textbf{Section} & \textbf{Topic} & \textbf{Related material} & \textbf{Start page} \\
\midrule
\guidepart{pipeline}{CARS from prediction to selection}{Figure~\ref{fig:framework}, Algorithm~\ref{alg:cert}}
\addlinespace
\guidepart{proofs}{Proofs}{}
\guideitem{proof-lemma1}{Why the betting capital is an e-value}{Lemma~\ref{lem:evalue}}
\guideitem{proof-lemma2}{Fixed-sequence testing}{Lemma~\ref{lem:fixseq}}
\guideitem{proof-thm}{Family-wise validity and selection}{Theorem~\ref{thm:fwer}, Corollary~\ref{cor:select}}
\guideitem{proof-prop1}{Optimal ranking at fixed coverage}{Proposition~\ref{prop:rank}}
\guideitem{proof-prop2}{Early stopping}{Proposition~\ref{prop:earlystop}}
\guideitem{proof-prop3}{Mixtures and selection}{Proposition~\ref{prop:mixture}}
\addlinespace
\guidepart{setup}{Experimental setup}{}
\guideitem{datasets}{Source items, scoring records, and preprocessing}{Tables~\ref{tab:count-reconciliation}--\ref{tab:a-to-b-expansion-split}}
\guideitem{metrics}{Risk, acceptance, and evaluation metrics}{Table~\ref{tab:selective-llm-scoring}}
\guideitem{dataflow}{Cross-fitting, validation, and audit sampling}{Eq.~(\ref{eq:linearize})}
\guideitem{ood}{Domain, task, and joint shifts}{Table~\ref{tab:ood-split-manifest}}
\guideitem{baselines}{Baseline implementations}{Table~\ref{tab:baselines}}
\guideitem{candidates}{Layer choices for each backbone}{Table~\ref{tab:resolved-layer-search-space}}
\addlinespace
\guidepart{robustness}{Search space and screening}{}
\guideitem{preregistration}{Choices fixed before the audit}{Table~\ref{tab:space}, Figure~\ref{fig:candidate-risk}}
\guideitem{gate-sensitivity}{Sensitivity to validation thresholds}{Table~\ref{tab:gate-sensitivity}}
\guideitem{random80}{Random-48 screening control}{Table~\ref{tab:random80}}
\guideitem{mstar}{Configurations selected across audits}{Table~\ref{tab:mstar}}
\guideitem{val-bias}{Validation bias}{}
\addlinespace
\guidepart{confidence-score-ablation}{Confidence scores and cross-fitting}{Tables~\ref{tab:confidence-score-ablation}--\ref{tab:signal-search-decomposition}}
\addlinespace
\guidepart{repr-ablation}{Representations and prediction heads}{}
\guideitem{layer-pooling}{Layer, pooling, and dataset-specific choices}{Tables~\ref{tab:layer-pooling} and~\ref{tab:dataset-selected-configs}}
\guideitem{sign-reversal}{Ranking reversals between ID and OOD}{}
\guideitem{c4-maps}{Positive coverage by dataset and layer}{Table~\ref{tab:c4-maps}}
\addlinespace
\guidepart{sensitivity}{Sensitivity analyses}{Table~\ref{tab:robustness-sensitivity}}
\guideitem{backbones}{Backbone comparison}{Table~\ref{tab:backbones-full}}
\guideitem{rhocal-grid}{Audit size, risk budget, and significance level}{Figure~\ref{fig:b-alpha-grid}}
\addlinespace
\guidepart{ood-diag}{Out-of-distribution diagnostics}{}
\guideitem{ood-breakdown}{Transfer of the fixed ID rule}{Tables~\ref{tab:ood-full} and~\ref{tab:ood-shift-summary}}
\guideitem{degradation}{Changes in acceptance and loss under shift}{}
\guideitem{matched-cov}{Ranking quality at matched coverage}{Figures~\ref{fig:risk-coverage} and~\ref{fig:score-quality}}
\addlinespace
\guidepart{additional}{Additional analyses}{}
\guideitem{score-violation}{SCoRE-SDR baseline}{}
\guideitem{paired-resplit-summary}{Acceptance differences across paired audits}{Table~\ref{tab:paired-id-rate-summary}}
\guideitem{confound}{Confound audit}{}
\guideitem{validity-sim}{Boundary-null simulation and clustered audit checks}{}
\addlinespace
\guidepart{reproducibility}{Reproducibility}{}
\guideitem{compute}{Hardware, software, and compute budget}{Table~\ref{tab:compute}}
\guideitem{seeds}{Seeds, data splits, and threshold grids}{Table~\ref{tab:threshold-grid-spec}}
\guideitem{hyperparams}{Reference hyperparameters}{Table~\ref{tab:hyperparams}}
\guideitem{runtime}{Runtime as the number of configurations grows}{Figure~\ref{fig:runtime-scaling}}
\guideitem{code}{Code availability}{}
\bottomrule
\end{tabular*}\par
\endgroup

\twocolumn
\appendix

\renewcommand{\topfraction}{0.90}
\renewcommand{\bottomfraction}{0.80}
\renewcommand{\textfraction}{0.08}
\renewcommand{\floatpagefraction}{0.75}
\renewcommand{\dbltopfraction}{0.90}
\renewcommand{\dblfloatpagefraction}{0.75}
\setcounter{topnumber}{3}
\setcounter{bottomnumber}{2}
\setcounter{totalnumber}{5}
\setcounter{dbltopnumber}{2}

\setcounter{secnumdepth}{2}
\setcounter{table}{0}
\renewcommand{\thetable}{A\arabic{table}}
\setcounter{figure}{0}
\renewcommand{\thefigure}{A\arabic{figure}}

\section{Method Overview: End-to-End Pipeline}
\label{app:pipeline}

\paragraph{Task.}
A frozen LLM judge scores a fixed batch of $N$ items, but ground-truth
labels are unavailable at deployment time. A confidence model~$s$ ranks
items by predicted unreliability; a threshold~$\lambda$ partitions the
batch into an accepted subset (handled by the model) and a deferred
subset (routed to a human). The goal is to find a configuration
$(m^\star,\lambda^\star)$ that \emph{maximizes coverage} (the fraction
of items accepted) while providing a statistical certificate that the
selective risk on the accepted set satisfies $\Rrisk\le b$ with
probability at least $1-\alpha$---even after searching over the
configuration space.

\paragraph{Approach.}
Rather than committing to a single confidence model, we construct a
\emph{family} of candidates along three design axes---hidden
representation layer~($H$), classification head~($C$), and score
function~($S$)---all built on frozen backbone representations extracted
in a single forward pass. The family is screened to a pre-registered
subset~$\Mcal$ ($|\Mcal|\le 48$) using training/validation data only.
All surviving configurations are then \emph{simultaneously certified} on
a held-out audit sample via betting e-values, with track-wise budget
allocation ensuring that only $|\Mcal|/\alpha$ capital (rather than
$T/\alpha$) is needed per test. The certified configuration with maximum
coverage is selected; the family-wise guarantee holds post-selection by
a set-inclusion argument (Corollary~\ref{cor:select}). Figure~\ref{fig:framework}
illustrates the architecture.

\paragraph{Pipeline.}
The procedure executes in five stages with strict data isolation
(see Figure~\ref{fig:framework}):

\smallskip
\noindent\textbf{Input:} batch $I=\{1,\ldots,N\}$, frozen backbone,
risk bound~$b$, level~$\alpha$, audit fraction~$\rhocal$.

\begin{enumerate}[leftmargin=*,nosep]

\item \textbf{Representation extraction.}
A single forward pass through the backbone caches hidden representations
$z_i$ at all candidate layers. This is the only inference cost; all
subsequent stages operate on cached vectors.

\item \textbf{Head training \& score construction}
(training/validation data only).
For each representation--head pair $(H,C)$, a light judge head is fitted with its own
probabilistic objective (Table~\ref{tab:hyperparams}); predictions are
decoded at the posterior median, which minimizes expected absolute error,
and MAE enters only through decoding and validation screening. Three score families
(direct-risk, hybrid-additive, and hybrid-GBDT) are
then constructed via two-level cross-fitting ($K{=}5$). The full
enumeration spans $4{\times}3{\times}4{\times}3=144$ candidate
configurations $m=(H,C,S)$; the next stage screens this pool.

\item \textbf{Screening}
(training/validation data only; no calibration labels).
Quality gates ($\Delta\nMAE{\le}0.01$, $\Delta\mathrm{QWK}{\ge}{-}0.02$
vs.\ the best single-layer baseline) retain at most 16 $(H,C)$ pairs.
Each pair keeps all three score families, giving ${\le}48$ configurations.
The surviving family~$\Mcal$, its threshold grids~$\{\Lambda_m\}$
(each with $L{=}8$ quantiles ordered strict-to-loose), and all
hyper-parameters ($b,\alpha,\rhocal$, and the rule for $\kappa_t$) are frozen before any
calibration label is read (Assumption~A3).

\item \textbf{Certification} (Algorithm~\ref{alg:cert}; calibration data).
Draw $\ncal=\lceil\rhocal N\rceil$ audit labels via ordered SRSWOR.
Set track budget $\eta=\alpha/|\Mcal|$.
For each configuration~$m$, test thresholds in strict-to-loose order:
compute the betting e-value $E_{m,\lambda}$; if
$E_{m,\lambda}\ge|\Mcal|/\alpha$ add $(m,\lambda)$ to the certified
set~$\Ccert$, otherwise stop the track.

\item \textbf{Selection.}
Return $\arg\max_{(m,\lambda)\in\Ccert}\cov_m(\lambda)$ with the
guarantee $\Pr(\Rrisk^{(\Psi)}>b)\le\alpha$
(Corollary~\ref{cor:select}). If $\Ccert=\varnothing$,
report \NOCERT{}.

\end{enumerate}

\paragraph{Output.}
A deployment rule: accept item~$i$ iff $s_{m^\star}(x_i)\le\lambda^\star$;
defer otherwise.

\paragraph{Data isolation.}
Stages~1--3 use training and validation labels exclusively.
Stage~4 is the sole consumer of calibration labels. This separation
ensures that the family~$\Mcal$ is fixed independently of the
certification draw, satisfying Assumption~(A3) and preserving the
family-wise guarantee (Theorem~\ref{thm:fwer}).


\section{Proofs}
\label{app:proofs}

Throughout, we use the notation and assumptions (A1)--(A4) stated in the
Guarantee section of the main paper. The batch has $N$ parents $a=1,\ldots,N$. For a fixed
rule $(m,\lambda)$ with $K$ accepted records, write
$Z_a=\sum_{i\in\mathcal B(a)}\Aacc_i(\lambda)\,d_i$,
$X_a=Z_a/D\in[0,1]$,
$\mu_m(\lambda)=\frac{1}{N}\sum_{a=1}^N X_a$, $u=bK/(ND)$,
and $S_{t-1}=\sum_{k<t}X_{\pi_k}$, where $\pi_t$ is the $t$th sampled
parent. The required remaining mean and e-value are
\begin{gather*}
q_t=\mathrm{clip}_{[0,1]}\!\Big(\frac{Nu-S_{t-1}}{N-t+1}\Big),\\[4pt]
E_{m,\lambda}=\prod_{t=1}^{\ncal}\bigl[1+\kappa_t(q_t-X_{\pi_t})\bigr],
\end{gather*}
with an adaptive bet $\kappa_t\in[0,1/(1-q_t)]$ that depends only on the
first $t-1$ draws.

\subsection{Proof of Lemma~\ref{lem:evalue} (Capital Is an E-value)}
\label{app:proof-lemma1}

\begin{proof}
Let $\mathcal F_{t-1}=\sigma\big((\pi_1,X_{\pi_1}),\ldots,(\pi_{t-1},X_{\pi_{t-1}})\big)$.
Then $S_{t-1}$ and $q_t$ are $\mathcal F_{t-1}$-measurable, and so is
$\kappa_t$ by (A4); both are predictable.

By Assumption~(A2), the calibration sample is drawn without replacement,
so conditional on $\mathcal F_{t-1}$ the next index $\pi_t$ is uniform on
the remaining set $I_{t-1}$ of $N-t+1$ parents. Therefore
\begin{align*}
\mathbb E[X_{\pi_t}\mid\mathcal F_{t-1}]
&=\frac{1}{N-t+1}\sum_{a\in I_{t-1}} X_a \\
&=\frac{N\mu_m(\lambda)-S_{t-1}}{N-t+1}
\;=:\;\bar X_{\mathrm{rem}}.
\end{align*}

Write $\tilde q_t=(Nu-S_{t-1})/(N-t+1)$. Under the null
$H_{m,\lambda}\colon \mu_m(\lambda)\ge u$, we have
$\bar X_{\mathrm{rem}}\ge\tilde q_t$. Since $X_a\in[0,1]$ implies
$\bar X_{\mathrm{rem}}\le 1$, the upper clip is inactive, so
$\min(1,\tilde q_t)=\tilde q_t$. As $x\mapsto\max(0,x)$ is
non-decreasing and $\bar X_{\mathrm{rem}}\ge 0$:
\[
q_t = \max(0,\tilde q_t) \le \bar X_{\mathrm{rem}}.
\]
Because $\kappa_t\ge0$ is $\mathcal F_{t-1}$-measurable, each betting
factor therefore satisfies
\[
\mathbb E\bigl[1+\kappa_t(q_t-X_{\pi_t})\mid\mathcal F_{t-1}\bigr]
= 1+\kappa_t(q_t-\bar X_{\mathrm{rem}}) \le 1.
\]
Each factor is nonnegative because $0\le\kappa_t\le1/(1-q_t)$ and
$X_{\pi_t}\le1$ give $1+\kappa_t(q_t-X_{\pi_t})\ge1-\kappa_t(1-q_t)\ge0$ (A4).
The product
$M_t=\prod_{k\le t}[1+\kappa_k(q_k-X_{\pi_k})]$ is thus a non-negative
supermartingale with $M_0=1$, giving
$\mathbb E[E_{m,\lambda}]=\mathbb E[M_{\ncal}]\le 1$.
\end{proof}

\subsection{Proof of Lemma~\ref{lem:fixseq} (Fixed-Sequence Validity)}
\label{app:proof-lemma2}

\begin{proof}
Fix a track~$m$ and let $k^\star$ index the first truly-bad pair
($\Rrisk^{(m)}(\lambda_{k^\star})>b$) in the pre-registered
strict-to-loose order. Because the procedure stops at the first failure,
no pair after position $k^\star$ is ever tested unless $k^\star$ itself is
certified. Hence
\[
\bigl\{\exists\text{ bad pair on track }m\text{ certified}\bigr\}
\subseteq
\bigl\{E_{m,\lambda_{k^\star}}\ge 1/\eta\bigr\}.
\]
Since $(m,\lambda_{k^\star})$ is truly bad, $H_{m,\lambda_{k^\star}}$
holds, so $\mathbb E[E_{m,\lambda_{k^\star}}]\le 1$ by Lemma~\ref{lem:evalue}. Markov's
inequality gives
$\Pr(E_{m,\lambda_{k^\star}}\ge 1/\eta)\le\eta$. A union bound over the
$|\Mcal|$ tracks yields
$|\Mcal|\cdot\eta=|\Mcal|\cdot\alpha/|\Mcal|=\alpha$.
\end{proof}

\subsection{Proof of Theorem~\ref{thm:fwer} and Corollary~\ref{cor:select}}
\label{app:proof-thm}

\begin{proof}
Theorem~\ref{thm:fwer} is Lemma~\ref{lem:fixseq} restated: the event
$\{\exists(m,\lambda)\in\Ccert:\Rrisk^{(m)}(\lambda)>b\}$ coincides with
$\{\exists(m,\lambda)\in\Ebad\cap\Ccert\}$, which has probability
$\le\alpha$.

For the corollary, let $\Psi$ be any rule returning an element of a
non-empty $\Ccert$. If the selected pair satisfies
$\Rrisk^{(\Psi)}>b$, it is simultaneously certified and truly bad:
\[
\bigl\{\Ccert\ne\varnothing\;\wedge\;\Rrisk^{(\Psi)}>b\bigr\}
\;\subseteq\;
\bigl\{\exists(m,\lambda)\in\Ebad\cap\Ccert\bigr\}.
\]
The inclusion is set-theoretic and holds regardless of whether $\Psi$ is
label-dependent, randomized, or adversarial.
\end{proof}

\subsection{Proof of Proposition~\ref{prop:rank} (Optimal Ranking Statistic)}
\label{app:proof-prop1}

\begin{proof}
Let $g^\star(\phi)=\mathbb E[d\mid\phi]$. For any
$\sigma(\phi)$-measurable acceptance set~$A$ with $P(A)=c$, the tower
property gives
\[
\mathbb E[d\mid A]
=\frac{\mathbb E[d\,\mathbf 1_A]}{P(A)}
=\frac{\mathbb E[g^\star(\phi)\,\mathbf 1_A]}{c}.
\]
Minimizing $\mathbb E[g^\star\,\mathbf 1_A]$ subject to $P(A)=c$ is
achieved by the sub-level set $\{g^\star\le\lambda_c\}$, so the optimal
acceptance rule thresholds $g^\star$. Replacing $d$ by
$\mathbf 1[\hat y\ne y]$ yields $g^\star=P(\mathrm{error}\mid\phi)$.
\end{proof}

\subsection{Proof of Proposition~\ref{prop:earlystop} (Early Stopping)}
\label{app:proof-prop2}

\begin{proof}
Order the records by increasing score $s$, and let
$d_{(i)}$ denote the corresponding realized loss.
For a positive-coverage threshold accepting the first
$k$ records, define
\[
R_k = \frac{1}{k}\sum_{i=1}^{k} d_{(i)}.
\]
If the score ranks realized losses perfectly, then
$d_{(1)} \le \cdots \le d_{(P)}$. Consequently,
\[
R_{k+1}-R_k
=
\frac{d_{(k+1)}-R_k}{k+1}
\ge 0.
\]
Thus, the true selective risk is nondecreasing with
coverage, and the thresholds satisfying $R_k\le b$
form a possibly empty prefix of the ordered threshold grid.

Nevertheless, a finite-sample audit may fail to certify
an earlier admissible threshold even when a later
admissible threshold would pass. Fixed-sequence stopping
can therefore incur a loss of certification power even
under perfect ranking.

Without perfect ranking, the admissible thresholds need
not form a prefix. For example, let $b=0.3$ and
$d=(0.5,0.5,0,0)$ in increasing score order.
Only the threshold accepting all four records satisfies
the risk constraint, with $R_4=0.25$.
If the first threshold fails certification, the procedure
stops before reaching this admissible threshold.

In either case, early stopping affects certification power
but does not compromise family-wise validity, which follows
from Lemma~\ref{lem:fixseq} independently of the ranking.
\end{proof}

\subsection{Proof of Proposition~\ref{prop:mixture} (Mixtures Cannot Select)}
\label{app:proof-prop3}

\begin{proof}
Under the intersection null $\bigcap_m H_{m,\lambda}$, each
$E_{m,\lambda}$ satisfies $\mathbb E[E_{m,\lambda}]\le 1$ (Lemma~\ref{lem:evalue}). By
linearity, $\mathbb E[\sum_m w_m E_{m,\lambda}]\le\sum_m w_m=1$, so the
mixture is a valid e-value for the intersection null only. Rejecting it
establishes that \emph{some} configuration is safe but identifies no
specific deployable pair.
\end{proof}

\section{Experimental setup details}
\label{app:setup}

\subsection{Dataset preprocessing}
\label{app:datasets}

The main paper and this appendix describe the same nested-expansion audit.
Approximately $35{,}000$ source items in the main paper are first divided at
the source-item level in A-space into training, validation, and target
partitions; the target A-space contains approximately $N=7{,}000$ parent units.
Each parent unit is expanded into a set of B-space records according to the
applicable domain, task, skill, rubric, or scoring dimension. The reference
target population therefore contains 36,866 B-space records.

For calibration, one ordered SRSWOR sample of $\ncal=350$ parent units is drawn
from these $N$ target A-space parent units. Each selected parent unit
simultaneously reveals all of its expanded B-space child records; in the
reference setting, these child records total about 1,843 on average. Thus, the same audit has two
counts: 350 parent units and about 1,843 expanded records on average. The main paper reports
parent-unit counts to remain aligned with the original item counts, whereas the
appendix reports record counts to reproduce record-level metrics, losses, and
tables.

Table~\ref{tab:clean-domain-task-compact} summarizes the cleaned source
catalog. Table~\ref{tab:a-to-b-expansion-split} gives the frozen split and the
expanded B-space counts used by the experiments.

\begin{table}[t]
  \centering
  \small
  \setlength{\tabcolsep}{6pt}
  \renewcommand{\arraystretch}{1.18}

  \begin{tabular}{@{}lcc@{}}
    \toprule
    \textbf{Count level}
      & \makecell{\textbf{Reference}\\\textbf{population}}
      & \makecell{\textbf{Audit}\\\textbf{count}} \\
    \midrule

    \makecell[l]{Source items\\
      \normalfont\footnotesize Preprocessed items (5 benchmarks)}
      & $\approx 35{,}000$
      & -- \\

    \addlinespace[2pt]

    \makecell[l]{A-space\\
      \normalfont\footnotesize Parent audit units}
      & $N \approx 7{,}000$
      & $\ncal = 350$ \\

    \addlinespace[2pt]

    \makecell[l]{B-space\\
      \normalfont\footnotesize Records after parent expansion}
      & $36{,}866$
      & $\approx 1{,}843$ \\

    \bottomrule
  \end{tabular}

  \caption{Count reconciliation. Main-paper counts use A-space parent
  units, whereas appendix metrics use expanded B-space records. The audit
  record count is about 1,843 on average and varies across draws.}
  \label{tab:count-reconciliation}
\end{table}

\begin{table*}[t]
  \centering
  \small
  \setlength{\tabcolsep}{4pt}
  \renewcommand{\arraystretch}{1.08}

  \begin{tabular}{@{}lllrrl@{}}
    \toprule
    \textbf{Dataset}
      & \textbf{Cleaned domain/task scope}
      & \textbf{Expansion key}
      & \makecell{\textbf{Catalogue}\\\textbf{cells}}
      & \makecell{\textbf{Removed}\\\textbf{labels}}
      & \textbf{Label/loss} \\
    \midrule

    LongJudgeBench
      & 62 topics $\times$ 7 judging tasks
      & topic/task criteria
      & 840
      & 0
      & 0--100 / 0--10; range-nMAE \\

    RuVerBench
      & 2 domains $\times$ 3 check families
      & domain $\times$ check type
      & 494
      & 0
      & binary; 0/1 error \\

    FLASK
      & 10 domains $\times$ 12 skills
      & skill/rubric dimensions
      & 25,500
      & 27
      & 1--5; nMAE \\

    BiGGen-Bench
      & 9 capabilities $\times$ 77 tasks
      & capability/task label
      & 3,196
      & 4
      & 1--5; nMAE \\

    Prometheus FC
      & 1 domain $\times$ 1,000 tuples
      & rubric-tuple record
      & 99,952
      & 48
      & 1--5; nMAE \\

    \midrule
    \textbf{Total}
      & --
      & --
      & \textbf{129,982}
      & \textbf{79}
      & -- \\
    \bottomrule
  \end{tabular}

  \caption{%
    Cleaned source catalogue.
    The five benchmarks span long-form judgment, rubric verification,
    multi-skill evaluation, capability--task assessment, and rubric-based
    feedback, providing broad coverage across domains, tasks, label scales,
    and evaluation structures.
    B-space expansion and split counts are reported in
    Table~\ref{tab:a-to-b-expansion-split}.%
  }
  \label{tab:clean-domain-task-compact}
\end{table*}
\begin{table*}[t]
  \centering
  \small
  \setlength{\tabcolsep}{2.6pt}
  \renewcommand{\arraystretch}{1.08}

  \begin{tabular}{@{}lrrrrlrrrr@{}}
    \toprule
    \textbf{Dataset}
      & \makecell{\textbf{Catalogue}\\\textbf{cells}}
      & \makecell{\textbf{Cell}\\\textbf{train}}
      & \makecell{\textbf{Cell}\\\textbf{val.}}
      & \makecell{\textbf{Cell}\\\textbf{target}}
      & \makecell{\textbf{Expansion}\\\textbf{dimension}}
      & \makecell{\textbf{B-space}\\\textbf{total}}
      & \makecell{\textbf{B}\\\textbf{train}}
      & \makecell{\textbf{B}\\\textbf{val.}}
      & \makecell{\textbf{B}\\\textbf{ID}} \\
    \midrule

    LongJudgeBench
      & 840
      & 504
      & 168
      & 168
      & topic/task
      & 2,720
      & 1,632
      & 544
      & 544 \\

    RuVerBench
      & 494
      & 296
      & 99
      & 99
      & domain/check
      & 2,458
      & 1,475
      & 492
      & 491 \\

    FLASK
      & 25,500
      & 15,300
      & 5,100
      & 5,100
      & skill/rubric
      & 76,004
      & 45,602
      & 15,201
      & 15,201 \\

    BiGGen-Bench
      & 3,196
      & 1,918
      & 639
      & 639
      & capability/task
      & 3,196
      & 1,918
      & 639
      & 639 \\

    Prometheus FC
      & 99,952
      & 59,971
      & 19,990
      & 19,991
      & rubric tuple
      & 99,952
      & 59,971
      & 19,990
      & 19,991 \\

    \midrule
    \textbf{Total}
      & \textbf{129,982}
      & \textbf{77,989}
      & \textbf{25,996}
      & \textbf{25,997}
      & --
      & \textbf{184,330}
      & \textbf{110,598}
      & \textbf{36,866}
      & \textbf{36,866} \\
    \bottomrule
  \end{tabular}

  \caption{%
    Catalogue-to-B-space split.
    Child records inherit the parent split; target parent-unit counts are
    reconciled in Table~\ref{tab:count-reconciliation}.%
  }
  \label{tab:a-to-b-expansion-split}
\end{table*}
\paragraph{Audit and evaluation units.}
The ordered SRSWOR audit operates on A-space parent units. Once a parent unit
is sampled, all of its expanded B-space child records are revealed and
aggregated for the corresponding audit step. The e-value recursion is therefore
indexed by A-space parents, whereas predictions, losses, coverage, and
descriptive evaluation metrics are computed over B-space records. Accordingly,
350 parent units and about 1,843 expanded records on average describe the same reference audit at
two different levels.

\paragraph{Cluster estimand and restrictions.}
The certified estimand is the record-weighted finite-population risk over the
expanded B-space target induced by the frozen A-space parent population:
\[
  R_{\mathcal B}(\Psi)
  =
  \frac{\sum_{a\in\mathcal A}\sum_{i\in\mathcal B(a)}A_i^{\Psi}d_i}
       {\sum_{a\in\mathcal A}\sum_{i\in\mathcal B(a)}A_i^{\Psi}}.
\]
The random audit samples parent units \(a\), not individual child records. This
is valid because each selected parent reveals every child record in
\(\mathcal B(a)\), and the parent-level aggregate is fixed before sampling
once the rule \(\Psi\) is frozen. The guarantee is finite-population and
clustered: it applies to this frozen B-space target and does not claim coverage
for a new population, a different expansion ledger, or a rule changed after
target labels are accessed.

\paragraph{Filtering rules.}
A record is removed if any of the following conditions holds: (i) the true
label is missing or lies outside the valid range of the source data; (ii) the
required input fields cannot be retained within the backbone model's
8,192-token context window; or (iii) the corresponding source-level group
contains fewer than three records, making group-stratified splitting
impossible.

\paragraph{Prompt and parsing.}
All prompt templates are frozen before inference. The judge prompt used for
each record is the following template, with only the bracketed fields replaced
by dataset fields:
\begin{quote}
\raggedright
\textbf{Judge prompt.}\\
You are a strict pointwise evaluator. Grade only the dimension described by
the rubric.

\textbf{Instruction:}\\
\texttt{\{instruction\}}

\textbf{Reference answer:}\\
\texttt{\{reference\_answer\}}

\textbf{Candidate response:}\\
\texttt{\{candidate\_response\}}

\textbf{Rubric:}\\
\texttt{\{rubric\}}

\textbf{Semantic atom / rule to verify:}\\
\texttt{\{semantic\_atom\}}

\textbf{Required scoring format:}\\
\texttt{\{score\_instruction\}}

Return exactly one numeric score in the inclusive range
$[\texttt{\{score\_min\}},\texttt{\{score\_max\}}]$.
Do not output words, units, JSON, explanation, or more than one number.
\end{quote}

The parser extracts the first finite numeric value from the generated
completion and accepts it only if it lies within the specified score range;
otherwise, the output is marked invalid.

\paragraph{Score normalization.}
Each B-space record is assigned a dataset-specific bounded record-level loss.
For each dataset, let $y_{\min}$ and $y_{\max}$ denote its valid score range,
and clip predictions to that range. Then
\[
  d_i
  =
  \frac{
  |\operatorname{clip}(\hat y_i)-y_i|
  }{
  y_{\max}-y_{\min}
  }
  \in[0,1].
\]
For RuVerBench, we take the $\arg\max$ of the softmax output to obtain a hard
binary prediction $\hat y_i\in\{0,1\}$. Its binary absolute error equals 0/1
error; balanced accuracy is descriptive only, and certification risk uses the
loss defined above. For configuration $m$ and threshold $\lambda$, let
$A_i^{(m)}(\lambda)\in\{0,1\}$ indicate whether B-space record $i$ is accepted.
The certified risk is then
\[
  R_m(\lambda)
  =
  \frac{
  \sum_i A_i^{(m)}(\lambda)d_i
  }{
  \sum_i A_i^{(m)}(\lambda)
  }.
\]
This $R_m(\lambda)$ is the pooled record-weighted nMAE over accepted B-space
records. Thus, $R_m(\lambda)\le b$ is equivalent to an accepted-set nMAE no
greater than $b$. Here, $b$ is the risk bound. The bounded-mean reduction is
used only for finite-population mean testing; the controlled metric remains
accepted-set nMAE.

\paragraph{Macro-averaging convention.}
The nMAE reported in the main paper is the Macro-4 average, computed with equal
weight across the four ordinal datasets LongJudgeBench, FLASK, BiGGen-Bench,
and Prometheus. Macro-4 is descriptive only; the certificate still controls
pooled record-weighted accepted-set nMAE on the selected B-space target
population. RuVerBench is excluded from Macro-4 and is reported separately
using balanced accuracy.

\subsection{Metric definitions}
\label{app:metrics}

The controlled metric is accepted-set nMAE because the certificate bounds the
mean normalized loss among accepted records. The remaining metrics are
diagnostic: Spearman checks ranking agreement, F1 and balanced accuracy report
discrete-label quality, QWK checks ordinal consistency, and RC-10/AURC/PRR
measure how well a confidence score orders records from low to high risk.

\paragraph{Normalized MAE (nMAE).}
For an accepted set $A$ of B-space records,
\[
  \nMAE
  =
  \frac{1}{|A|}
  \sum_{i\in A}d_i,
\]
where $d_i$ is the record-level normalized absolute loss defined above. This
set-level nMAE equals $R_m(\lambda)$ on the corresponding acceptance set;
Macro-4 gives equal weight to the four ordinal datasets and is used only for
descriptive aggregation.

\paragraph{Spearman rank correlation.}
The Spearman correlation coefficient is computed on the acceptance set using
the ranks of $\hat y$ and $y$. Let $r_i=\operatorname{rank}(\hat y_i)$ and
$s_i=\operatorname{rank}(y_i)$. Then
\[
  \rho_{\mathrm S}
  =
  \frac{
    \sum_{i\in A}(r_i-\bar r)(s_i-\bar s)
  }{
    \sqrt{\sum_{i\in A}(r_i-\bar r)^2}
    \sqrt{\sum_{i\in A}(s_i-\bar s)^2}
  }.
\]
Average ranks are used for ties. Higher values indicate stronger rank
agreement.

\paragraph{Support-weighted F1.}
For discrete rating labels in applicable datasets, we report support-weighted
F1. Let $\mathcal C$ be the label set and $n_c=|\{i\in A:y_i=c\}|$. Then
\[
  \mathrm{F1}_{\mathrm w}
  =
  \sum_{c\in\mathcal C}
  \frac{n_c}{\sum_{c'\in\mathcal C}n_{c'}}
  \mathrm{F1}_c,
  \qquad
  \mathrm{F1}_c
  =
  \frac{
    2\,\mathrm{Prec}_c\,\mathrm{Rec}_c
  }{
    \mathrm{Prec}_c+\mathrm{Rec}_c
  }.
\]

\paragraph{Balanced accuracy.}
For RuVerBench, balanced accuracy is defined as
\[
  \frac{\mathrm{TPR}+\mathrm{TNR}}{2}.
\]

\paragraph{Quadratic-weighted kappa (QWK).}
QWK uses quadratic penalties to measure large disagreements between ordinal
labels. When applicable, it is used for screening through the following
condition:
\[
  \Delta\mathrm{QWK}\ge -0.02.
\]

\paragraph{Coverage-grid metrics.}
For a score $s_i$ and a target coverage $c\in(0,1]$, let $A_c(s)$ be the
accepted set obtained by thresholding $s_i$ at the smallest threshold whose
empirical coverage is at least $c$; boundary ties are accepted. Its selective
risk is
\[
  r_s(c)=\frac{1}{|A_c(s)|}\sum_{i\in A_c(s)} d_i .
\]
The RC-10 value uses the fixed grid
\[
\begin{aligned}
  \mathcal C_{10} &= \{0.05,0.10,\ldots,0.50\},\\
  \mathrm{RC\text{-}10}(s)
  &=
  \frac{1}{10}\sum_{c\in\mathcal C_{10}} r_s(c).
\end{aligned}
\]
For an ordered grid $c_1<\cdots<c_K$, AURC is the normalized trapezoidal area
under the risk--coverage curve:
\[
  \mathrm{AURC}(s)
  =
  \frac{1}{c_K-c_1}
  \sum_{k=1}^{K-1}(c_{k+1}-c_k)
  \frac{r_s(c_k)+r_s(c_{k+1})}{2}.
\]
The matched-coverage panel in Figure~\ref{fig:risk-coverage} uses the coverage grid
\(\{0.05,0.10,0.20,0.30,0.40\}\). Prediction--rejection performance is
\[
  \mathrm{PRR}(s)
  =
  \frac{\mathrm{AURC}_{\mathrm{rand}}-\mathrm{AURC}(s)}
       {\mathrm{AURC}_{\mathrm{rand}}-\mathrm{AURC}_{\mathrm{oracle}}},
\]
where the random baseline is independent of the losses and the oracle sorts
records by increasing $d_i$. Thus PRR is 0 for random rejection and 1 for the
oracle ordering.

RC-10, AURC, and PRR are computed on B-space evaluation records within each
dataset and split condition. When a table reports an ID or OOD macro value, the
final value is the equal-weight Macro-4 mean over LongJudgeBench, FLASK,
BiGGen-Bench, and Prometheus. RuVerBench is binary and is reported separately.
The random and oracle AURC terms in PRR are computed on the same dataset,
condition, coverage grid, and accepted-record denominator as the score being
evaluated.

\paragraph{Violation aggregation.}
For resplit $r=1,\ldots,R$, let $\Psi_r$ be the deployed rule if a positive
certificate is returned. For a finite target population $\mathcal U$, define
\[
  V_r(\mathcal U)
  =
  \mathbf 1\{\Ccert_r\ne\varnothing,\ R_{\mathcal U}(\Psi_r)>b\}.
\]
The reported violation count is \(\sum_{r=1}^R V_r(\mathcal U)\), usually shown
as ``count/$R$''; here \(R=300\) unless a table states a different number of
resplits. \NOCERT{} runs are not violations. Certification success is
\(\sum_r \mathbf 1\{\Ccert_r\ne\varnothing\}/R\), and
\NOCERT{} is its complement. ID violations use
\(\mathcal U=\mathcal B_{\mathrm{ID}}\), the pooled B-space ID target
population. OOD tables use the same formula on the full named OOD target
population. Because the ID certificate does not cover that population, these
entries are reported as OOD exceedances. Clopper--Pearson intervals use the
same numerator and denominator as the displayed count.

\subsection{Data flow and cross-fitting}
\label{app:dataflow}

The experimental workflow comprises three label-isolated stages. First, we
freeze a 60/20/20 split under a prespecified source-level
grouped-stratification scheme and propagate it to the candidate catalogue
cells. The corresponding cell-level ledger counts are 77,989 training cells,
25,996 validation cells, and 25,997 target cells. These values record only the
full available pool and the split; the main paper's A-space parent audit
population is given in Table~\ref{tab:count-reconciliation}. Each parent unit
is then expanded into one or more B-space records. All records generated by the
same parent unit inherit the same data partition, cross-fitting fold, and OOD
assignment.

The sets
\[
  \mathcal B_{\mathrm{tr}},\qquad
  \mathcal B_{\mathrm{val}},\qquad
  \mathcal B_{\mathrm{ID}}
\]
denote the expanded B-space records inherited from the training, validation,
and ID target source-level partitions, respectively. Their record counts are
denoted by
\[
  N_{\mathrm{tr}}^{B},\qquad
  N_{\mathrm{val}}^{B},\qquad
  N_{\mathrm{ID}}^{B}.
\]
These B-space counts usually exceed the corresponding parent-unit counts
because a parent unit may contribute multiple records for different tasks,
domains, skills, rubrics, or evaluation dimensions. The record ledger is
\[
  N_{\mathrm{tr}}^{B}=110,598,\qquad
  N_{\mathrm{val}}^{B}=36,866,\qquad
  N_{\mathrm{ID}}^{B}=36,866.
\]
Predictions, losses, coverage, risk, descriptive metrics, and violations are
all computed per B-space record; the random sampling unit in ordered SRSWOR and
the recursive steps of the e-value are A-space parent units. Let $\mathcal
  A_{\mathrm{ID}}$ be the target parent-unit population in the main paper,
denoted there by $\mathcal U_{\mathrm{ID}}$. Then
\[
\begin{aligned}
  \mathcal U_{\mathrm{ID}} &= \mathcal A_{\mathrm{ID}},
  & |\mathcal U_{\mathrm{ID}}| &= N\approx7{,}000,\\
  \mathcal B_{\mathrm{ID}} &= \bigcup_{a\in\mathcal A_{\mathrm{ID}}}\mathcal B(a),
  & |\mathcal B_{\mathrm{ID}}| &= 36{,}866.
\end{aligned}
\]

\paragraph{Stage 1: Training.}
This stage uses B-space records in $\mathcal B_{\mathrm{tr}}$, which inherit
the 60\% source-level training partition.
\begin{enumerate}[nosep,leftmargin=*]
  \item Extract and cache hidden representations $z_i$ for all training B-space
        records. A single backbone forward pass is reused across configurations.
  \item Construct five outer folds by source-level parent unit. All B-space records
        derived from the same parent unit are always kept in the same outer fold.
  \item Generate out-of-fold judge predictions $\hat y_i^{\mathrm{OOF}}$ for B-space
        records and calculate the corresponding dataset-specific bounded losses
        $d_i^{\mathrm{OOF}}\in[0,1]$.
  \item Fit confidence-score models using training-fold features and OOF losses.
        Learned risk features additionally use an inner five-fold split, also grouped
        by source-level parent unit, to ensure that labels from any source unit never
        enter the confidence score for records derived from that unit.
\end{enumerate}

\paragraph{Stage 2: Validation screening.}
This stage uses B-space records in $\mathcal B_{\mathrm{val}}$, which inherit
the 20\% source-level validation partition. Prediction heads and
confidence-score models are fitted and screened independently within each
dataset. At certification, configuration $m$ is a complete rule trajectory
frozen before the audit; it may include dataset-specific layer, pooling,
prediction-head, or score components. The bound $|\Mcal|\le48$ counts complete
trajectories entering pooled certification; the five datasets do not have
separate certification families.
\begin{enumerate}[nosep,leftmargin=*]
  \item Retrain every candidate $(H,C)$ pair on the complete expanded training
        partition $\mathcal B_{\mathrm{tr}}$.
  \item Evaluate nMAE, QWK, and the design criterion $J(m)$ on $\mathcal
          B_{\mathrm{val}}$.
  \item Apply the quality gate relative to the best qualifying single-layer baseline:
        \[
          \Delta\nMAE\le0.01,
          \qquad
          \Delta\mathrm{QWK}\ge-0.02.
        \]
  \item Retain at most 16 $(H,C)$ pairs and instantiate three score families
        (direct-risk, hybrid-additive, and hybrid-GBDT) for each
        pair, yielding at most $16\times3=48$ certification trajectories.
\end{enumerate}

\paragraph{Stage 3: Certification.}
This stage records two levels simultaneously: the risk target is the expanded
ID B-space population, whereas the random audit universe $\mathcal
  U_{\mathrm{ID}}$ in the main paper consists of its A-space parent units:
\[
\begin{aligned}
  \mathcal U_{\mathrm{ID}} &= \mathcal A_{\mathrm{ID}}=\{1,\ldots,N\},\\
  \mathcal B_{\mathrm{ID}} &= \bigcup_{a\in\mathcal U_{\mathrm{ID}}}\mathcal B(a),
  & |\mathcal B_{\mathrm{ID}}| &= 36,866.
\end{aligned}
\]
Here, $N\approx7,000$ is the target audit universe in the main paper; 36,866 is
the record-level risk population obtained by expanding that universe. The value
1,843 is the average number of B-space records obtained by expanding the selected A-space
parent units.
\begin{enumerate}[nosep,leftmargin=*]
  \item Before revealing any target audit losses, freeze the parent population
        $\mathcal U_{\mathrm{ID}}$, its generated B-space population $\mathcal
          B_{\mathrm{ID}}$, the candidate family $\Mcal$, the threshold grid, and its
        testing order.
  \item Draw one ordered SRSWOR audit of parent units from $\mathcal U_{\mathrm{ID}}$,
        with sample size
        \[
        \begin{aligned}
          \ncal &= \left\lceil\rho_{\mathrm{cal}}N\right\rceil,\\
          \rho_{\mathrm{cal}} &= 5\%,\\
          \ncal &= \lceil0.05\times7,000\rceil=350.
        \end{aligned}
        \]
        Let $S$ denote these 350 parent units; their expanded records total about 1,843 on average.
  \item Form parent-unit aggregates from the revealed B-space losses and run the
        certification algorithm. The output is the
        certified family $\Ccert$ and the selected rule.
  \item Report coverage and accepted-set descriptive metrics on the B-space remainder
        set derived from unaudited parent units:
        \[
          \mathcal E_{\mathrm{ID}}
          =
          \mathcal B_{\mathrm{ID}}\setminus\bigcup_{a\in S}\mathcal B(a).
        \]
\end{enumerate}

\paragraph{Certification population and descriptive evaluation population.}
The true risk in certificates and post hoc violations both target the full
finite population $\mathcal B_{\mathrm{ID}}$. Expanded records from audited
parent units are not removed from the risk definition. Descriptive metrics,
including acceptance rate, Macro-4 nMAE, Spearman correlation, support-weighted
F1, and BAcc, are reported on the unaudited remainder set $\mathcal
  E_{\mathrm{ID}}=\mathcal B_{\mathrm{ID}}\setminus\bigcup_{a\in S}\mathcal
  B(a)$. Recertified OOD experiments use the same rule: certificates and
violations target the full $\mathcal U_k$, whereas descriptive metrics are
reported on the remainder set after removing records expanded from audited
parent units. If a purely diagnostic protocol does not draw an OOD audit, that
remainder set is $\mathcal U_k$.

\paragraph{Label isolation.}
Training labels are used only in Stage 1, validation labels only in Stage 2,
and target audit labels only in Stage 3. Grouping at the source-level parent
unit prevents different B-space-expanded records from the same original source
unit from crossing training, validation, target, or cross-fitting partitions.
The hard bound $|\Mcal|\le48$ is fixed before audit labels are observed; the
validation stage determines which qualifying configurations occupy those slots.

\subsection{OOD split construction}
\label{app:ood}

\paragraph{Task and domain inheritance.}
Each B-space record inherits the task, domain, and OOD assignment of its parent
A-space unit while retaining its own skill, rubric, or evaluation dimension.
OOD assignment is completed before expansion, so records derived from the same
source unit never appear in both the ID and OOD partitions.

Three OOD settings evaluate empirical transfer beyond the scope of the ID
certificate:

\begin{itemize}[nosep,leftmargin=*]
  \item \textbf{Domain-OOD}: parent units are partitioned along each benchmark's native domain scope so that held-out domains (or disjoint rubric-domain groups when a benchmark has a single native domain, as in Prometheus FC) are excluded from training and validation and evaluated only in the OOD target set.
  \item \textbf{Task-OOD}: parent units are partitioned along each benchmark's native task-family scope so that held-out task families or rubric-tuple groups are excluded from training and validation and evaluated only in the OOD target set.
  \item \textbf{Joint-OOD}: parent units are partitioned jointly across both the native domain scope and the native task-family scope so that held-out groups from neither axis appear in training or validation.
\end{itemize}
After constructing each native OOD holdout, we deterministically subsample it
to match the per-dataset ID counts. The three OOD conditions therefore have
the same B-space sizes but contain different held-out parent units. The OOD assignments are frozen before any OOD evaluation labels are accessed.
Each scale-matched OOD target contains 36,866 B-space records, with per-dataset
counts of $(544,491,15{,}201,639,19{,}991)$. If recertified, parent units are
sampled from the corresponding frozen A-space population using
$\ncal=\lceil\rho_{\mathrm{cal}}N\rceil$.

\begin{table*}[t]
  \centering
  \setlength{\tabcolsep}{2.2pt}
  \renewcommand{\arraystretch}{1.04}
  \begin{adjustbox}{max width=\textwidth,center}
  \begin{tabular}{@{}llp{0.22\textwidth}p{0.24\textwidth}rr@{}}
    \toprule
    \textbf{Dataset}
      & \makecell{\textbf{OOD}\\\textbf{condition}}
      & \textbf{Native domain scope}
      & \textbf{Native task-family scope}
      & \makecell{\textbf{Target}\\catalogue cells}
      & \makecell{\textbf{B target}\\\textbf{records}} \\
    \midrule
    LongJudgeBench
      & Domain
      & 62 native topics/groups
      & \na
      & 168
      & 544 \\
    LongJudgeBench
      & Task
      & \na
      & 7 judging tasks
      & 168
      & 544 \\
    LongJudgeBench
      & Joint
      & 62 native topics/groups
      & 7 judging tasks
      & 168
      & 544 \\
    \addlinespace
    RuVerBench
      & Domain
      & \makecell[l]{deepresearch;\\agentic\_coding}
      & \na
      & 99
      & 491 \\
    RuVerBench
      & Task
      & \na
      & \makecell[l]{Outcome/Requirement;\\Reasoning/Execution;\\Compliance/Form}
      & 99
      & 491 \\
    RuVerBench
      & Joint
      & \makecell[l]{deepresearch;\\agentic\_coding}
      & three check families
      & 99
      & 491 \\
    \addlinespace
    FLASK
      & Domain
      & 10 FLASK domains
      & \na
      & 5,100
      & 15,201 \\
    FLASK
      & Task
      & \na
      & 12 FLASK skills
      & 5,100
      & 15,201 \\
    FLASK
      & Joint
      & 10 FLASK domains
      & 12 FLASK skills
      & 5,100
      & 15,201 \\
    \addlinespace
    BiGGen-Bench
      & Domain
      & 9 capabilities
      & \na
      & 639
      & 639 \\
    BiGGen-Bench
      & Task
      & \na
      & 77 official tasks
      & 639
      & 639 \\
    BiGGen-Bench
      & Joint
      & 9 capabilities
      & 77 official tasks
      & 639
      & 639 \\
    \addlinespace
    Prometheus FC
      & Domain
      & prometheus rubric domain
      & \na
      & 19,991
      & 19,991 \\
    Prometheus FC
      & Task
      & \na
      & 1,000 rubric tuples
      & 19,991
      & 19,991 \\
    Prometheus FC
      & Joint
      & prometheus rubric domain
      & 1,000 rubric tuples
      & 19,991
      & 19,991 \\
    \midrule
    \textbf{Matched OOD total}
      & each
      & condition-specific union
      & condition-specific union
      & \textbf{25,997}
      & \textbf{36,866} \\
    \bottomrule
  \end{tabular}
  \end{adjustbox}
  \caption{OOD split manifest. The scope columns list each benchmark's native domain and task-family catalog (matching Table~\ref{tab:clean-domain-task-compact}) from which held-out parent units are partitioned under each OOD condition; the rightmost columns report the scale-matched target catalogue cells and expanded B-space records.}
  \label{tab:ood-split-manifest}
\end{table*}
Table~\ref{tab:ood-split-manifest} summarizes the native domain and task-family
scope used to construct each OOD condition together with the scale-matched OOD
target sizes at the expanded record level, rather than enumerating only the
held-out subset of labels. OOD recertification instead samples unique A-space
parent units, using the same pooled audit design as ID
($N\approx7{,}000$ and $n_{\mathrm{cal}}=350$), because SRSWOR must preserve
source-level clustering.
This paper uses two OOD protocols. Appendix~\ref{app:ood-diag} fixes the ID rule
and performs stress testing only; the ID certificate covers only the ID
population. Appendices~\ref{app:repr-ablation} and~\ref{app:mstar} reselect and
recertify on scale-matched Domain-OOD, Task-OOD, and Joint-OOD populations.
Each new certificate applies only to its corresponding OOD target population.

\subsection{Baseline implementation details}
\label{app:baselines}

Table~\ref{tab:baselines} summarizes the implementation conventions for all
controlled baselines and search variants in the main results.

\begin{table*}[t]
  \centering
  \small
  \setlength{\tabcolsep}{4pt}
  \renewcommand{\arraystretch}{1.1}

  \begin{adjustbox}{max width=\textwidth}
    \begin{tabular}{@{}llll@{}}
      \toprule
      \textbf{Method}
                                          & \textbf{Signal}
                                          & \textbf{Certification method}
                                          & \textbf{Construction and key setting}                                                                  \\
      \midrule

      \multicolumn{4}{@{}l}{\textit{A. Full-population judge-model quality}}                                                                       \\
      \addlinespace[2pt]
      Direct Judge
                                          & --
                                          & --
                                          & Backbone-model decoding                                                                                \\

      Representation Probe                & --                                                         & --                 & Frozen linear probe  \\

      LoRA Judge                          & --                                                         & --                 & LoRA $r=16$          \\

      \midrule
      \multicolumn{4}{@{}l}{\textit{B. Uncertified confidence comparisons}}                                                                        \\
      \addlinespace[2pt]
      Verbalized Confidence
                                          & Textual confidence
                                          & None
                                          & Prompted output                                                                                        \\

      Predictive Entropy                  & Logit entropy                                              & None               & Empirical threshold  \\

      ViM                                 & Residual norm                                              & None               & PCA rank 64          \\

      Direct-Risk Head                    & OOF risk                                                   & None               & Five-fold OOF        \\

      Hybrid Novelty--Difficulty          & Additive hybrid                                            & None               & Nested cross-fitting \\

      \midrule
      \multicolumn{4}{@{}l}{\textit{C. Fixed-configuration risk control}}                                                                          \\
      \addlinespace[2pt]
      Pred.\ Entropy + WSR
                                          & Logit entropy
                                          & WSR
                                          & $L=8$ slices                                                                                          \\

      SCoRE-SDR native-interface baseline & Native SCoRE-SDR input                                     & SCoRE-SDR          &
      Native implementation; operational comparison only                                                                                           \\

      Fixed Hybrid + Serfling-FST         & Fixed hybrid score                                         & Serfling-FST       & Fixed-$N$
      Serfling bound, $L=8$                                                                                                                       \\

      Fixed Hybrid + WSR                  & Fixed hybrid score                                         & WSR                & $L=8$ slices        \\

      \midrule
      \multicolumn{4}{@{}l}{\textit{D. Configuration-family search}}                                                                               \\
      \addlinespace[2pt]
      Na\"ive Joint Search
                                          & Search-derived
                                          & None
                                          & $\arg\min_{m} \hat R_{ID}(m)$, $|\Mcal|=48$, no correction                                             \\

      Flat e-Bonferroni + WSR             & Search-derived                                             & Flat correction    & Uniform $w_{m,\lambda}=1/T$ over
      $T=384$ configuration--threshold pairs                                                                                                                     \\

      Validation Champion + WSR           & Validation-best                                            & WSR                & $w_{m^*}=1$, where
      $m^*=\arg\min_m \hat R_{val}(m)$                                                                                                             \\

      Posterior Exp.\ Deviation + WSR     & Posterior risk                                             & WSR                & Single trajectory
      using posterior mean risk                                                                                                                    \\

      Occam-Wt.\ e-Bonferroni + WSR       & Search-derived                                             & Occam weights      & By complexity,
      $w_m \propto 2^{-\mathrm{rank}(m)}$, $|\Mcal|=48$                                                                                            \\

      Valid.-Wt.\ e-Bonferroni + WSR      & Search-derived                                             & Validation weights & $w_m
      \propto \exp(-\hat R_{val}(m)/\tau)$, $\tau=0.05$, $|\Mcal|=48$                                                                              \\

      \textbf{CARS (ours)}
                                          & \textbf{Search-derived}
                                          & \textbf{Per-trajectory WSR}
                                          & Each trajectory uses $\boldsymbol{\eta=\alpha/|\Mcal|}$                                                \\

      Within-Family Oracle + WSR          & Test-label Oracle                                          & WSR                & $m^*=\arg\min_m \hat
      R_{test}(m)$, post hoc label Oracle                                                                                                          \\

      \bottomrule
    \end{tabular}
  \end{adjustbox}

  \caption{Summary of methods in the main results. Group C shares the same backbone model, judge predictions, threshold grid, and target population; Group D additionally searches representation, prediction-head, and score configurations. SCoRE-SDR is included as a native-interface baseline. In e-Bonferroni, $w_m$ is the nonnegative normalized weight of configuration $m$; WSR is the Waudby-Smith--Ramdas bounded-mean betting test.}
  \label{tab:baselines}
\end{table*}

\paragraph{SCoRE-SDR native-interface baseline.}
SCoRE-SDR is evaluated through its native interface on the same task records
and fixed judge predictions. Its metrics provide an operational comparison,
while its native certificate remains distinct from the CARS configuration-level
guarantee. See Appendix~\ref{app:score-violation}.

\subsection{Candidate set}
\label{app:candidates}

The layer search space for representation candidates is
\[
  \{0.25,0.50,0.75,1.00\}.
\]
Relative-depth selectors are used for cross-architecture comparisons. Let the
backbone contain $L_B$ transformer blocks indexed by $1,\ldots,L_B$. The
selector $q$ resolves to block $\ell(q)=\lceil qL_B\rceil$. Let $\mathcal H_B$
denote the resulting set of distinct layers. The legal search space is
\[
  |\mathcal H_B|\times3\times4\times3=4\times3\times4\times3=144
\]
for every backbone in Table~\ref{tab:resolved-layer-search-space}, which lists
the resolved blocks. The final certification family satisfies $|\Mcal|\le48$.

\begin{table}[t]
  \centering
  \small
  \setlength{\tabcolsep}{3.5pt}
  \renewcommand{\arraystretch}{1.08}
  \begin{adjustbox}{max width=\columnwidth}
  \begin{tabular}{@{}lclcc@{}}
    \toprule
    \textbf{Backbone model}
      & $\boldsymbol{L_B}$
      & \textbf{Resolved layers}
      & $\boldsymbol{|\mathcal H_B|}$
      & \makecell{\textbf{Legal}\\\textbf{configs}} \\
    \midrule
    Qwen3.5-0.8B       & 24 & 6, 12, 18, 24  & 4 & 144 \\
    \textbf{Qwen3.5-2B-Inst. (reference)}
                       & \textbf{24} & \textbf{6, 12, 18, 24} & \textbf{4} & \textbf{144} \\
    Qwen3.5-4B         & 32 & 8, 16, 24, 32  & 4 & 144 \\
    Llama-3.2-1B-Inst. & 16 & 4, 8, 12, 16   & 4 & 144 \\
    Llama-3.2-3B-Inst. & 28 & 7, 14, 21, 28  & 4 & 144 \\
    Gemma-3-1B-IT      & 26 & 7, 13, 20, 26  & 4 & 144 \\
    Gemma-3-4B-IT      & 34 & 9, 17, 26, 34  & 4 & 144 \\
    \bottomrule
  \end{tabular}
  \end{adjustbox}
  \caption{The resolved layer search space for each backbone model. The
  relative-depth selector $q\in\{0.25,0.50,0.75,1.00\}$ is parsed as
  $\ell(q)=\lceil qL_B\rceil$. Legal configurations refer to
  $\vert{}\mathcal H_B\vert{}\times3\times4\times3$ before filtering.}
  \label{tab:resolved-layer-search-space}
\end{table}

\paragraph{Stages A--B: representation and prediction-head screening.}
For the reference backbone with 24 blocks, the four selectors resolve to
blocks 6, 12, 18, and 24. Combining them with three pooling rules and four
prediction-head types gives
\[
  4\times3\times4=48
\]
representation--pooling--prediction-head triples. The validation quality gate
and QWK ranking retain at most 16 triples.

\paragraph{Stage C: confidence-score construction.}
Three score families are constructed: direct-risk, hybrid-additive, and
hybrid-GBDT. Posterior uncertainty and ViM novelty enter the hybrids as
features and serve as baselines, but are not searched as score families.
Each retained triple is paired with all three score families, producing at most
\[
  16\times3=48
\]
configuration trajectories.

\paragraph{Final configuration family.}
The configuration family entering certification satisfies $|\Mcal|\le48$. If
fewer than 48 configurations pass screening, the critical value
$|\Mcal|/\alpha$ uses the actual family size; unused slots do not increase the
multiplicity penalty.

\section{Search Space and Screening Robustness}
\label{app:robustness}

This section specifies the freezing order of the staged screening procedure and
examines how screening affects certification power.

\subsection{Preregistration Protocol}
\label{app:preregistration}

The values $16$, $8$, $48$, and $96$ appearing in the paper refer to different
parts of the experimental design:

\begin{itemize}[nosep,leftmargin=*]
  \item \textbf{16 retained triples}: The maximum number of representation--pooling--prediction-head triples retained after validation screening. This is a design choice.

  \item \textbf{$L=8$ thresholds}: The number of thresholds prespecified and sequentially evaluated within each configuration track.

  \item \textbf{48}: The prespecified hard cap $|\Mcal|$ for the reference certification family. The reference experiment uses 16 retained triples and three score families (direct-risk, hybrid-additive, and hybrid-GBDT), yielding $16\times3=48$ configuration tracks.

  \item \textbf{96}: The largest configuration-family size evaluated in the separate scalability analysis, independently of the reference screening procedure.
\end{itemize}

The preregistered candidate set of layer selectors is
\[
  \{0.25,0.50,0.75,1.00\}.
\]
Relative-depth selectors are used for cross-architecture comparisons. Let
the backbone contain $L_B$ transformer blocks, indexed by $1,\ldots,L_B$. The
selector $q$ resolves to block $\lceil qL_B\rceil$. The valid search space has
size
\[
  |\mathcal H_B|\times3\times4\times3=4\times3\times4\times3=144.
\]

For the reference 24-block backbone, the four selectors resolve to blocks 6,
12, 18, and 24. Combining them with three pooling rules and four
prediction heads gives \(4\times3\times4=48\) valid
representation--pooling--prediction-head triples before screening. Expanding
each triple over three score families gives \(4\times3\times4\times3=144\) valid
configurations before screening.

\paragraph{Temporal order.}
The protocol follows a strict temporal order:

\begin{enumerate}[nosep,leftmargin=*]
  \item Fix $|\Mcal|\le48$, $L=8$, $b=0.30$, $\alpha=0.10$,
        $\rho_{\mathrm{cal}}=5\%$, and the adaptive rule for $\kappa_t$. These are design parameters and
        are not modified using target audit labels.

  \item Run the screening and score-construction stages on the training and validation
        data to determine which configurations enter the reference configuration
        family.

  \item Freeze the candidate set $\Mcal$, the threshold grids ${\Lambda_m}$, and their
        testing order.

  \item \textbf{Only after these steps}, draw the ordered SRSWOR audit and begin revealing target labels.
\end{enumerate}

\paragraph{Why the cap is conservative.}
If screening yields $|\Mcal'|<48$ configurations, the family entering
certification is smaller, and the critical value $|\Mcal'|/\alpha$ is also
below the reference value $48/\alpha=480$. Unused capacity is not included in
the multiplicity correction. The reported reference experiment uses 48 final
tracks, returns a positive certificate in all 300 audit resplits, achieves an
ID coverage of $0.407$, and records 0/300 ID violations.

\begin{figure}[t]
    \centering
    \includegraphics[width=0.95\columnwidth]{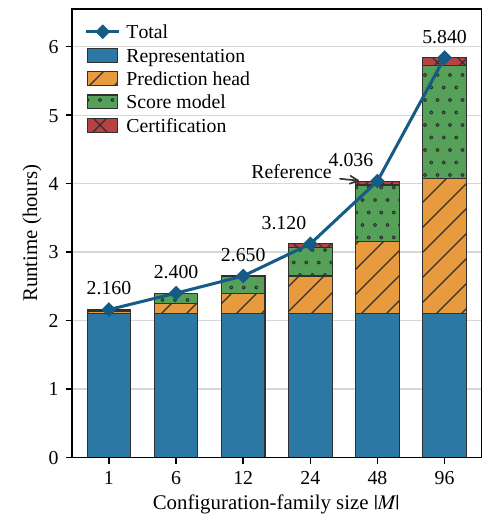}
    \caption{Runtime scaling with configuration-family size.
    Stacked bars decompose the runtime into representation extraction,
    prediction-head fitting, score-model fitting, and certification.
    The line reports total runtime. Representation extraction and peak
    GPU memory remain fixed because all configurations reuse the same
    cached hidden states; the family-size sweep changes only the
    CPU-side stages.}
    \label{fig:runtime-scaling}
\end{figure}

\paragraph{Consistency with Figure~\ref{fig:candidate-risk} in the main paper.}
The scalability analysis evaluates $|\Mcal|\in\{1,6,12,24,48,96\}$ to show
how coverage changes with configuration-family size; the corresponding runtimes
are reported in Figure~\ref{fig:runtime-scaling}. Each point uses the
corresponding family size in the critical value $|\Mcal|/\alpha$, with the
reference operating point $|\Mcal|=48$ highlighted. The mean ID coverage of
CARS increases from approximately $0.29$ at $|\Mcal|=1$ to approximately $0.42$
at $|\Mcal|=96$. The Flat pairwise allocation increases only from
approximately $0.15$ to $0.21$. Under the reference setting, the separate
summary over 300 resplits reports an ID coverage of $0.407$ for CARS and
$0.205$ for Flat pairwise e-Bonferroni.

\subsection{Quality-Gate Sensitivity}
\label{app:gate-sensitivity}

To assess sensitivity to the quality-gate thresholds,
Table~\ref{tab:gate-sensitivity} evaluates several settings around the
reference values:

\begin{table}[t]
  \centering
  \small
  \setlength{\tabcolsep}{3.5pt}
  \renewcommand{\arraystretch}{1.06}
  \begin{adjustbox}{max width=\columnwidth}
  \begin{tabular}{@{}lrrrrr@{}}
    \toprule
    \textbf{Variant}
      & \(\boldsymbol{\Delta}\)\textbf{nMAE}
      & \(\boldsymbol{\Delta}\)\textbf{QWK}
      & \(\boldsymbol{|\mathcal P|}\)
      & \textbf{ID Cov.}
      & \textbf{Viol.} \\
    \midrule

    \multicolumn{6}{@{}l}{\textit{Reference setting}} \\
    \textbf{Baseline}
      & \(\mathbf{0.010}\)
      & \(\mathbf{-0.020}\)
      & \(\mathbf{48}\)
      & \(\mathbf{0.407}\)
      & \(\mathbf{0/300}\) \\

    \addlinespace[2pt]
    \multicolumn{6}{@{}l}{\textit{Joint-gate stringency}} \\
    Strict
      & 0.005
      & \(-0.010\)
      & 48
      & 0.381
      & 0/300 \\
    Loose
      & 0.020
      & \(-0.035\)
      & 48
      & 0.419
      & 0/300 \\
    Very loose
      & 0.030
      & \(-0.055\)
      & 48
      & 0.402
      & 2/300 \\

    \addlinespace[2pt]
    \multicolumn{6}{@{}l}{\textit{Single-gate ablations}} \\
    Stricter nMAE only
      & 0.005
      & \(-0.020\)
      & 48
      & 0.386
      & 0/300 \\
    Stricter QWK only
      & 0.010
      & \(-0.010\)
      & 48
      & 0.395
      & 0/300 \\

    \addlinespace[2pt]
    \multicolumn{6}{@{}l}{\textit{Candidate-pool size}} \\
    Small pool
      & 0.010
      & \(-0.020\)
      & 24
      & 0.358
      & 0/300 \\
    Medium pool
      & 0.010
      & \(-0.020\)
      & 36
      & 0.389
      & 0/300 \\
    Large pool
      & 0.010
      & \(-0.020\)
      & 72
      & 0.413
      & 0/300 \\

    \bottomrule
  \end{tabular}
  \end{adjustbox}
  \caption{%
    Sensitivity to validation gates and candidate-pool size.
    Results are averages over 300 paired audit resplits; boldface
    denotes the reference setting. The candidate pool $\mathcal P$
    is constructed before restricting the final certification family
    to $|\mathcal M|\le 48$.
  }
  \label{tab:gate-sensitivity}
\end{table}

The guarantee holds provided that the configuration family is frozen before the
target audit labels are observed. Under the strict gates, ID coverage is
$0.381$, compared with $0.407$ under the reference thresholds. Relaxing the
gates to $(0.020,-0.035)$ increases coverage to $0.419$. Under the very loose
setting $(0.030,-0.055)$, coverage decreases to $0.402$, with 2/300 ID
violations recorded. This occurs because relaxing the gates changes the
composition of the configuration family under the fixed cap of 48 tracks.

\subsection{Random-48 Baseline}
\label{app:random80}

To separate the effect of screening from the validity of the certification
procedure, Table~\ref{tab:random80} uniformly samples 48 configurations from
the 144 valid configurations resolved for the reference 24-block backbone and
applies the same CARS certification procedure:

\begin{table}[t]
  \centering
  \small
  \setlength{\tabcolsep}{3pt}
  \renewcommand{\arraystretch}{1.08}
  \begin{adjustbox}{max width=\columnwidth}
  \begin{tabular}{@{}lccc@{}}
    \toprule
    \textbf{Selection method}
      & \makecell{\textbf{ID}\\\textbf{coverage}}
      & \makecell{\textbf{Successful}\\\textbf{runs}}
      & \makecell{\textbf{Violation}\\\textbf{count}} \\
    \midrule

    \textbf{Staged (reference)}
      & \textbf{0.407}
      & \textbf{300/300}
      & \textbf{0/300} \\

    Random-48 (mean $\pm$ std)
      & $0.318\pm0.024$
      & $292\pm8$/300
      & 0/6000 \\

    Random-48 (best of 20)
      & 0.357
      & 300/300
      & 0/300 \\

    Random-48 (worst of 20)
      & 0.278
      & 279/300
      & 0/300 \\

    \bottomrule
  \end{tabular}
  \end{adjustbox}
  \caption{%
    Random-48 screening control. Each run randomly selects 48 of the
    144 valid configurations from the reference 24-block backbone and
    applies the same CARS protocol. The mean row summarizes 20 random
    subsets; its violation count therefore covers
    $20\times300=6{,}000$ resplits.
  }
  \label{tab:random80}
\end{table}

\paragraph{Observed results.}
Random-48 achieves a mean unconditional coverage of $0.318\pm0.024$, below the
$0.407$ achieved by staged screening. The best random subset reaches $0.357$,
whereas the worst reaches $0.278$ and is successfully certified in 279/300
resplits. Relative to the mean random subset, screening improves coverage by
$0.089$; relative to the best random subset, it improves coverage by $0.050$.
No erroneous certification is observed across the 6,000 random-subset resplits,
consistent with the configuration-family guarantee.

\subsection{Composition of the Selected Configuration ($m^\star$ Distribution)}
\label{app:mstar}
Table~\ref{tab:mstar} reports the modal components of the selected $m^\star$
over 300 resplits, whereas Table~\ref{tab:dataset-selected-configs} reports
the best dataset-slice configurations; the two need not coincide. The ID row
uses pooled ID certification, while the OOD rows use independent reselection
and recertification on size-matched populations under the same audit setting
($N\approx7,000$, $\ncal=350$, 36,866 B-space records, and about 1,843 expanded audit
records on average). Appendix~\ref{app:ood-diag} instead evaluates the fixed ID rule under
OOD.

\begin{table}[t]
  \centering
  \small
  \setlength{\tabcolsep}{3pt}
  \renewcommand{\arraystretch}{1.12}
  \begin{adjustbox}{max width=\columnwidth}
    \begin{tabular}{@{}lcccc@{}}
      \toprule
      \textbf{Condition}
       & \textbf{Layer}
       & \textbf{Pooling}
       & \textbf{Prediction Head}
       & \textbf{Score}            \\
      \midrule
      ID
       & \makecell{Relative 0.50   \\(212/300)}
       & \makecell{mean+max        \\(185/300)}
       & \makecell{CORAL           \\(176/300)}
       & \makecell{hybrid-additive \\(245/300)} \\
      Domain-OOD
       & \makecell{Relative 0.50   \\(198/300)}
       & \makecell{mean            \\(155/300)}
       & \makecell{logistic          \\(140/300)}
       & \makecell{hybrid-additive \\(210/300)} \\
      Task-OOD
       & \makecell{Relative 1.00   \\(168/300)}
       & \makecell{mean+max        \\(172/300)}
       & \makecell{CORAL           \\(151/300)}
       & \makecell{hybrid-additive \\(135/300)} \\
      Joint-OOD
       & \makecell{Relative 1.00   \\(142/300)}
       & \makecell{mean            \\(138/300)}
       & \makecell{logistic          \\(125/300)}
       & \makecell{hybrid-additive \\(112/300)} \\
      \bottomrule
    \end{tabular}
  \end{adjustbox}
  \caption{Modal composition of $m^\star$ over 300 resplits. Each cell reports the most frequently selected option and its selection count. The OOD rows are based on independent OOD reselection and recertification.}
  \label{tab:mstar}
\end{table}

Dataset-level selections continue to differ. LongJudgeBench selects relative
depth $0.50$, mean+max pooling, CORAL, and hybrid-additive. RuVerBench selects
relative depth $0.75$, mean pooling, logistic regression, and direct-risk. FLASK
selects relative depth $0.50$, mean pooling, logistic regression, and
hybrid-additive. BiGGen-Bench selects relative depth $0.75$, last-token
pooling, MLP, and hybrid-GBDT. Prometheus selects relative depth $0.50$,
mean+max pooling, logistic regression, and hybrid-additive.

Across the 300 resplits, relative depth $0.50$ is the most frequently selected
layer in 212 runs. Mean+max is the most frequently selected pooling rule in 185
runs. CORAL is the most frequently selected prediction head in 176 runs.
Hybrid-additive is the most frequently selected score family in 245 runs. The
dataset-slice positive-coverage map of the joint certificate provides another
perspective. The relative-depth-$0.50$ configuration enables the joint
certificate to achieve positive coverage on an average of $4.20$ dataset
slices, compared with $2.40$ for the final relative layer. These are
slice-level statistics of the joint certificate, rather than results from
independent per-dataset certifications. The difference is $1.80$ datasets,
equivalent to 36.0 percentage points of the five-dataset total. Rounded to one
decimal place, the comparison is 4.2 versus 2.4 dataset slices.

\subsection{Validation-Bias Analysis}
\label{app:val-bias}

Validation screening affects certification coverage. The
configuration-family-level validity result nevertheless remains applicable:

\begin{enumerate}[nosep,leftmargin=*]
  \item \textbf{Validity applies to the frozen configuration family.}
        The configuration-family error-rate result in Appendix~\ref{app:proof-thm} applies to any resolved configuration family, provided that its configurations, threshold grids, and testing order are fixed before the target audit labels are revealed. The family may be constructed using independent training and validation data.

  \item \textbf{Coverage is a power property.}
        Screening increases expected certification coverage by retaining configurations that are more likely to be certified. It may change both coverage and the \mbox{No-Certificate} rate; multiplicity correction is still applied to the entire frozen certification family.

  \item \textbf{Descriptive evaluation is performed on held-out data.}
        Validation labels determine the composition of the configuration family, audit labels determine certification, and the descriptive accepted-set metrics are evaluated on the held-out target remainder $\mathcal E_{\mathrm{ID}}$. The reported metrics do not reuse validation observations.
\end{enumerate}

\paragraph{Residual issue: mismatch between the validation and target distributions.}
If the validation split differs from the target population, screening may
select configurations with weaker rankings or lower certification power. This
typically appears as lower coverage or a higher \mbox{No-Certificate} rate. The
configuration-family guarantee remains applicable. At the reference operating
point, CARS returns a positive certificate in all 300 resplits, achieves an
unconditional ID coverage of $0.407$, and records 0/300 ID violations. This
indicates adequate certification power under the current splits; whether the
validation and target distributions are fully aligned still requires a separate
assessment.

\section{Confidence-score ablation}
\label{app:confidence-score-ablation}

Table~\ref{tab:confidence-score-ablation} holds the backbone model, prediction
rule, candidate family, threshold grid, and certification backend fixed,
varying only the confidence score. This ablation is a separate run at its
own operating point, so its certified coverages are lower than the
reference-setting values in the main paper (Fixed Hybrid + WSR, $0.246$) and
should be compared only within the table. Its risk--loss correlation is
computed over all records, not over the accepted subset used in
Figure~\ref{fig:score-quality}. The fully cross-fitted Hybrid-additive
achieves the highest OOD correlation, the lowest OOD RC-10, and the highest
certified coverage.

\begin{table}[t]
  \centering
  \small
  \setlength{\tabcolsep}{3pt}
  \renewcommand{\arraystretch}{1.08}
  \begin{adjustbox}{max width=\columnwidth}
  \begin{tabular}{@{}lccc@{}}
    \toprule
    \textbf{Score family}
      & \makecell{\textbf{Risk--loss} $\boldsymbol{\rho\uparrow}$\\
                  \textbf{ID / OOD}}
      & \makecell{\textbf{RC-10} $\boldsymbol{\downarrow}$\\
                  \textbf{ID / OOD}}
      & \makecell{\textbf{Certified}\\
                  \textbf{coverage} $\boldsymbol{\uparrow}$\\
                  \textbf{ID}} \\
    \midrule

    MSP
      & 0.181 / 0.088
      & 0.191 / 0.251
      & 0.041 \\

    Energy
      & $-0.121$ / $-0.095$
      & 0.230 / 0.288
      & 0.000 \\

    Mahalanobis
      & 0.074 / 0.061
      & 0.201 / 0.245
      & 0.052 \\

    RMD
      & 0.058 / 0.049
      & 0.204 / 0.239
      & 0.048 \\

    kNN
      & 0.119 / 0.082
      & 0.186 / 0.262
      & 0.034 \\

    Standard ViM
      & 0.061 / 0.072
      & 0.196 / 0.241
      & 0.055 \\

    Novelty only
      & 0.102 / 0.135
      & 0.157 / 0.234
      & 0.091 \\

    Error head only
      & 0.091 / 0.078
      & 0.174 / 0.253
      & 0.063 \\

    Novelty + error head
      & 0.215 / 0.188
      & 0.148 / 0.226
      & 0.108 \\

    \textbf{\makecell[l]{Cross-fitted\\Hybrid-additive}}
      & \textbf{0.226 / 0.201}
      & \textbf{0.136 / 0.215}
      & \textbf{0.135} \\

    Hybrid-GBDT
      & 0.212 / 0.184
      & 0.142 / 0.221
      & 0.129 \\

    \bottomrule
  \end{tabular}
  \end{adjustbox}

  \caption{%
    Confidence-score ablation over 300 paired resplits.
    Risk--loss correlation is Spearman's $\rho$ between predicted risk
    and observed loss; RC-10 is the mean selective risk over ten
    coverage levels. Certified coverage is reported only for ID because
    OOD is an uncertified stress test.
  }
  \label{tab:confidence-score-ablation}
\end{table}

Among single detectors, Energy performs worst: both its ID and OOD correlations
are negative ($-0.121$ and $-0.095$), and its OOD RC-10 is $0.288$. Among the
remaining conventional detectors, MSP has the highest OOD correlation
($0.088$), RMD has the lowest OOD RC-10 ($0.239$), and Standard ViM has the
highest certified coverage ($0.055$).

Fused scores perform better. With novelty alone, the OOD correlation is
$0.135$, the OOD RC-10 is $0.234$, and certified coverage is $0.091$. Adding
the error head raises the OOD correlation to $0.188$ and reduces RC-10 to
$0.226$; certified coverage is $0.108$. The fully cross-fitted Hybrid-additive
attains the highest OOD correlation ($0.201$), the lowest OOD RC-10 ($0.215$),
and the highest certified coverage ($0.135$). Hybrid-GBDT achieves an OOD
correlation of $0.184$, an OOD RC-10 of $0.221$, and certified coverage of
$0.129$, slightly below Hybrid-additive. The accepted-set correlation in
Figure~\ref{fig:score-quality} is higher ($\rho=0.612$ for the full hybrid
model) because it is computed only on the accepted subset after threshold
selection.

\begin{table}[t]
  \centering
  \small
  \setlength{\tabcolsep}{3.5pt}
  \renewcommand{\arraystretch}{1.10}
  \begin{adjustbox}{max width=\columnwidth}
  \begin{tabular}{@{}lccc@{}}
    \toprule
    \textbf{Variant}
      & \makecell{\textbf{OOD}\\\textbf{RC-10} $\downarrow$}
      & \makecell{\textbf{OOD}\\$\boldsymbol{\rho}$ $\uparrow$}
      & \makecell{\textbf{ID certified}\\\textbf{coverage} $\uparrow$} \\
    \midrule

    Novelty only
      & 0.234
      & 0.130
      & 0.091 \\

    Error head only
      & 0.249
      & 0.094
      & 0.063 \\

    Novelty + error head
      & 0.222
      & 0.191
      & 0.106 \\

    \makecell[l]{Three-way fusion\\(in-sample fitting)}
      & 0.223
      & 0.179
      & 0.120 \\

    \textbf{\makecell[l]{Full cross-fitted\\hybrid model}}
      & \textbf{0.215}
      & \textbf{0.201}
      & \textbf{0.135} \\

    \bottomrule
  \end{tabular}
  \end{adjustbox}
  \caption{%
    Fusion and cross-fitting ablation.
    All variants use the same score prediction, candidate family,
    threshold grid, prior, and WSR certification backend.
    Values are point estimates from 300 paired audit resplits.
  }
  \label{tab:fusion-crossfit-ablation}
\end{table}

Table~\ref{tab:fusion-crossfit-ablation} isolates novelty, the error head, and
cross-fitting. Several targeted variants are refit here, whereas
Table~\ref{tab:confidence-score-ablation} compares a broader family of scores.
The shared reference point is the fully cross-fitted Hybrid-additive:
$(\text{OOD RC-10},\text{OOD }\rho,\text{certified
    coverage})=(0.215,0.201,0.135)$. Adding the error head reduces OOD RC-10 from $0.234$ to $0.222$, raises correlation from $0.130$ to $0.191$, and
yields certified coverage of $0.106$.

Cross-fitting reduces OOD RC-10 from $0.223$ to $0.215$ and raises certified
coverage by $0.015$, from $0.120$ to $0.135$. Its effect on the final deployment
objective is larger than its effect on any single ranking summary metric.

\begin{table}[t]
  \centering
  \small
  \setlength{\tabcolsep}{2.2pt}
  \renewcommand{\arraystretch}{1.08}

  \begin{tabular}{@{}lccc@{}}
    \toprule
    \textbf{Method}
      & \makecell{\textbf{Acceptance} $\uparrow$\\
                  \textbf{ID / OOD}}
      & \makecell{\textbf{Ord.\ nMAE} $\downarrow$\\
                  \textbf{ID / OOD}}
      & \makecell{\textbf{ID}\\\textbf{viol.}} \\
    \midrule

    Entropy + WSR
      & 0.152 / 0.108
      & 0.198 / 0.240
      & 0/300 \\

    Post.\ Exp.\ Dev.\ + WSR
      & 0.268 / 0.198
      & 0.198 / 0.241
      & 0/300 \\

    Fixed Hybrid + Serfling
      & 0.214 / 0.156
      & 0.164 / 0.198
      & 0/300 \\

    Fixed Hybrid + WSR
      & 0.246 / 0.181
      & 0.176 / 0.211
      & 0/300 \\

    Flat $(m,\lambda)$ e-Bonf.\ + WSR
      & 0.205 / 0.151
      & 0.171 / 0.205
      & 0/300 \\

    Occam-Wt.\ e-Bonf.\ + WSR
      & 0.298 / 0.241
      & 0.181 / 0.216
      & 0/300 \\

    Val.-Wt.\ e-Bonf.\ + WSR
      & 0.331 / 0.263
      & 0.197 / 0.235
      & 0/300 \\

    \textbf{CARS (ours)}
      & \textbf{0.407 / 0.311}
      & \textbf{0.145 / 0.181}
      & \textbf{0/300} \\

    Family Oracle + WSR
      & 0.438 / 0.348
      & 0.128 / 0.162
      & 0/300 \\

    \bottomrule
  \end{tabular}

  \caption{%
    Signal, certification, and search decomposition over 300 paired
    audit resplits. Values are reported as ID/OOD. No-Certificate is
    counted as zero in the unconditional acceptance rate. Oracle uses
    post hoc target labels for controlled comparison only.
  }
  \label{tab:signal-search-decomposition}
\end{table}

Table~\ref{tab:signal-search-decomposition} separates the effects of the
signal, certification backend, and search. In the fixed-configuration WSR
comparison, replacing predictive entropy with the fixed hybrid score raises the
ID acceptance rate from $0.152$ to $0.246$, an absolute gain of $0.094$.
Posterior expected deviation reaches $0.268$, exceeding predictive entropy by
$0.116$.

Across the searched configuration family, CARS attains an ID acceptance rate of
$0.407$, compared with $0.205$ for flat pairwise e-Bonferroni, a difference of
$0.202$. CARS also exceeds validation-weighted e-Bonferroni ($0.331$). Its
advantage over fixed hybrid WSR is $0.161$; this difference combines
configuration search with a change in multiplicity structure. CARS recovers
$0.407/0.438=92.9\%$ of the within-family Oracle coverage.

\section{Representation and Prediction-Head Ablations}
\label{app:repr-ablation}

\subsection{Layer $\times$ Pooling Metrics with a Fixed Logistic-Regression Head}
\label{app:layer-pooling}

\begin{table*}[t]
      \centering
      \small
      \setlength{\tabcolsep}{4pt}
      \renewcommand{\arraystretch}{1.08}
      \begin{adjustbox}{max width=\textwidth}
            \begin{tabular}{@{}llcccccccc@{}}
                  \toprule
                                   &                                        & \multicolumn{4}{c}{\textbf{ID}}
                                   & \multicolumn{4}{c}{\textbf{Joint-OOD}}                                                                                            \\
                  \cmidrule(lr){3-6}\cmidrule(lr){7-10}
                  \textbf{Layer}
                                   & \textbf{Pooling}
                                   & \textbf{Full nMAE} $\downarrow$
                                   & \textbf{Accept}
                                   & \textbf{Accepted nMAE} $\downarrow$
                                   & \makecell{\textbf{Cert.}                                                                                                          \\\textbf{Freq.} $\uparrow$}
                                   & \textbf{Full nMAE} $\downarrow$
                                   & \textbf{Accept}
                                   & \textbf{Accepted nMAE} $\downarrow$
                                   & \makecell{\textbf{Recert.}                                                                                                        \\\textbf{Freq.} $\uparrow$} \\
                  \midrule
                  Relative 0.25    & mean                                   & 0.338                            & 0.086 & 0.294 & 0.110 & 0.357 & 0.015 & 0.298 & 0.047 \\
                  Relative 0.25    & last                                   & 0.345                            & 0.050 & 0.292 & 0.067 & 0.358 & 0.007 & 0.295 & 0.020 \\
                  Relative 0.25    & mean+max                               & 0.331                            & 0.120 & 0.288 & 0.157 & 0.348 & 0.030 & 0.292 & 0.073 \\
                  \addlinespace
                  Relative 0.50    & mean                                   & 0.271                            & 0.395 & 0.158 & 0.943 & 0.302 & 0.305 & 0.185 & 0.837 \\
                  Relative 0.50    & last                                   & 0.282                            & 0.368 & 0.175 & 0.887 & 0.318 & 0.275 & 0.205 & 0.750 \\
                  Relative 0.50    & mean+max                              & 0.262                            & 0.407 & 0.147 & 0.957 & 0.295 & 0.328 & 0.172 & 0.870 \\
                  \addlinespace
                  Relative 0.75    & mean                                   & 0.276                            & 0.388 & 0.165 & 0.910 & 0.305 & 0.298 & 0.192 & 0.803 \\
                  Relative 0.75    & last                                   & 0.269                            & 0.392 & 0.162 & 0.923 & 0.312 & 0.287 & 0.194 & 0.797 \\
                  Relative 0.75    & mean+max                               & 0.274                            & 0.388 & 0.168 & 0.917 & 0.309 & 0.292 & 0.198 & 0.790 \\
                  \addlinespace
                  Relative 1.00    & mean                                   & 0.295                            & 0.216 & 0.243 & 0.383 & 0.322 & 0.085 & 0.268 & 0.187 \\
                  Relative 1.00    & last                                   & 0.303                            & 0.184 & 0.252 & 0.353 & 0.334 & 0.060 & 0.275 & 0.150 \\
                  Relative 1.00    & mean+max                               & 0.287                            & 0.246 & 0.237 & 0.433 & 0.318 & 0.105 & 0.258 & 0.217 \\
                  \bottomrule
            \end{tabular}
      \end{adjustbox}
      \caption{Layer--pooling ablation with a fixed logistic-regression head. Acceptance uses $b=0.30$; accepted-set nMAE is Macro-4 over the four ordinal datasets. Frequencies are proportions over 300 resplits.}
      \label{tab:layer-pooling}
\end{table*}

Table~\ref{tab:layer-pooling} fixes the logistic-regression prediction head and
compares layer and pooling choices. The packaged ablation ledger extends the
same columns to each prediction head, dataset/macro slice, ID split, and
Joint-OOD split. The dataset-specific components in
Table~\ref{tab:dataset-selected-configs} jointly define one frozen pooled
policy. They are fitted separately within their corresponding dataset slices,
but they are not searched, certified, or counted as five independent
configuration families. In CARS, the complete five-slice policy is treated as
one configuration trajectory, and $|\Mcal|$ counts such complete trajectories.

\paragraph{Dataset-specific components of the joint rule.}
Table~\ref{tab:dataset-selected-configs} reports the components used by the
joint certification rule for each dataset. The five components are frozen as
one joint policy before auditing.

\begin{table*}[t]
      \centering
      \small
      \setlength{\tabcolsep}{5pt}
      \renewcommand{\arraystretch}{1.08}
      \begin{adjustbox}{max width=\textwidth}
            \begin{tabular}{@{}lllllccc@{}}
                  \toprule
                  \textbf{Dataset}
                                 & \textbf{Layer}
                                 & \textbf{Pooling}
                                 & \textbf{Head}
                                 & \textbf{Score}
                                 & \textbf{Full metric}
                                 & \textbf{Accepted metric}
                                 & \makecell{\textbf{Positive-coverage}                                                                             \\\textbf{count}} \\
                  \midrule
                  LongJudgeBench & Relative 0.50                        & mean+max & CORAL    & hybrid-additive & 0.331 nMAE & 0.152 nMAE & 300/300 \\
                  RuVerBench     & Relative 0.75                        & mean     & logistic & direct-risk     & 0.742 BAcc & 0.812 BAcc & 300/300 \\
                  FLASK          & Relative 0.50                        & mean     & logistic & hybrid-additive & 0.312 nMAE & 0.143 nMAE & 300/300 \\
                  BiGGen-Bench   & Relative 0.75                        & last     & MLP      & hybrid-GBDT     & 0.345 nMAE & 0.158 nMAE & 300/300 \\
                  Prometheus     & Relative 0.50                        & mean+max & logistic & hybrid-additive & 0.261 nMAE & 0.127 nMAE & 300/300 \\
                  \bottomrule
            \end{tabular}
      \end{adjustbox}
      \caption{Dataset-specific components of the joint CARS rule. Ordinal datasets use nMAE; RuVerBench uses descriptive BAcc. The formal certificate is issued over the union of B-space ID records from all five datasets.}
      \label{tab:dataset-selected-configs}
\end{table*}

\paragraph{Main observations.}
The selected configurations vary across datasets. LongJudgeBench, FLASK, and Prometheus select relative depth 0.50, BiGGen-Bench and RuVerBench select relative depth 0.75; relative depth 1.00 is not selected. Mean, last-token, and mean+max pooling each appear at least once, as do logistic regression, CORAL, and MLP prediction heads. No single layer, pooling rule, prediction head, or confidence score is selected across all five datasets. Full-population and accepted-set metrics answer different questions and should therefore be interpreted separately.

\subsection{Sign Reversals between ID and OOD}
\label{app:sign-reversal}

A sign reversal occurs when the ordering of two configurations changes between
ID and Joint-OOD. For nMAE, define
\[
      \Delta_e(A,B)=\nMAE_e(A)-\nMAE_e(B),
\]
where \(e\in\{\mathrm{ID},\mathrm{OOD}\}\). A reversal occurs when
\[
      \Delta_{\mathrm{ID}}(A,B)\Delta_{\mathrm{OOD}}(A,B)<0 .
\]
Certification success rates are treated similarly, using the higher-is-better
direction.

The 12 valid layer--pooling configurations yield
\[
      \binom{12}{2}=66
\]
unordered pairs. Based on the matched result tensor behind
Table~\ref{tab:layer-pooling},
\[
      N_{\mathrm{rev}}^{\mathrm{nMAE}}=4,
      \qquad
      N_{\mathrm{rev}}^{\mathrm{cert}}=2 .
\]
The reversal rates are \(4/66=6.1\%\) for full-population nMAE and
\(2/66=3.0\%\) for certification success. Ties are excluded. Most pairwise
rankings therefore preserve their direction under Joint-OOD.

\subsection{Dataset-Slice Positive-Coverage Map for the Joint Certificate}
\label{app:c4-maps}

Intermediate-layer representations allow the joint
certificate to achieve positive coverage on more dataset slices than the final
layer. For dataset \(d\), layer \(\ell\), and audit resplit \(r\), define
\[
      I_{d,\ell,r}=\mathbf{1}\{c_{d,\ell,r}>0\}.
\]
The positive-coverage frequency for dataset slice \(d\) is
\[
      p_{d,\ell}
      =
      \frac{1}{300}\sum_{r=1}^{300}I_{d,\ell,r}.
\]
The average number of covered dataset slices is
\[
      \overline K_\ell
      =
      \sum_{d=1}^{5}p_{d,\ell}
      =
      \frac{1}{300}\sum_{r=1}^{300}\sum_{d=1}^{5}I_{d,\ell,r}.
\]

Table~\ref{tab:c4-maps} reports the per-dataset positive-coverage frequencies
under fixed pooling and head choices, isolating the effect of layer depth.

\begin{table}[t]
      \centering
      \small
      \setlength{\tabcolsep}{3.5pt}
      \renewcommand{\arraystretch}{1.08}
      \begin{adjustbox}{max width=\columnwidth}
      \begin{tabular}{@{}lcccccc@{}}
            \toprule
            \textbf{Layer}
                                   & \textbf{LJB}
                                   & \textbf{RVB}
                                   & \textbf{FLASK}
                                   & \textbf{BGBn}
                                   & \textbf{Prom}
                                   & \(\boldsymbol{\overline K_\ell}\)                                                                                     \\
            \midrule
            Relative 0.25          & 0.763                             & 0.690          & 0.717          & 0.593          & 0.663          & 3.43          \\
            \textbf{Relative 0.50} & \textbf{0.927}                    & \textbf{0.893} & \textbf{0.883} & \textbf{0.770} & \textbf{0.730} & \textbf{4.20} \\
            Relative 0.75          & 0.847                             & 0.790          & 0.843          & 0.633          & 0.687          & 3.80          \\
            Relative 1.00          & 0.567                             & 0.440          & 0.630          & 0.343          & 0.423          & 2.40          \\
            \bottomrule
      \end{tabular}
      \end{adjustbox}
      \caption{Dataset-slice positive-coverage frequencies of the joint certificate by representation depth. Each cell is the fraction of 300 resplits with positive coverage on that dataset slice.}
      \label{tab:c4-maps}
\end{table}

The comparison is
\[
      \begin{aligned}
            \overline K_{0.50}                    & = 4.20,  &
            \overline K_{1.00}                    & = 2.40,    \\
            \overline K_{0.50}-\overline K_{1.00} & = 1.80 .
      \end{aligned}
\]
Across the joint audit resplits, relative depth 0.50 covers an average of 4.20
dataset slices per resplit, compared with 2.40 for the final relative layer.
Rounded to one decimal place, this is 4.2 versus 2.4 slices.
Expressed as proportions of the five datasets, these values are
\[
      \frac{4.20}{5}=84.0\%,
      \qquad
      \frac{2.40}{5}=48.0\%,
\]
a difference of 36.0 percentage points.

This is an observational comparison under the fixed pipeline after training. It
shows that relative depth 0.50 gives greater slice coverage in the current
pipeline; it does not establish pairwise superiority for every configuration.
The direction is consistent across all five datasets, with the largest gaps for RuVerBench and BiGGen-Bench.

\section{Full Sensitivity Grid}
\label{app:sensitivity}

\subsection{All Backbone Models}
\label{app:backbones}

Table~\ref{tab:backbones-full} reports the complete comparison of all backbone
models under the reference CARS setting.

\begin{table*}[t]
  \centering
  \small
  \setlength{\tabcolsep}{5.5pt}
  \renewcommand{\arraystretch}{1.08}
  \begin{adjustbox}{max width=\textwidth}
  \begin{tabular}{@{}lccccccc@{}}
    \toprule
    \multirow{2}{*}{\textbf{Backbone}}
                       & \multicolumn{2}{c}{\textbf{Full-population nMAE} $\downarrow$}
                       & \multicolumn{2}{c}{\textbf{Acceptance Rate} $\uparrow$}
                       & \multicolumn{2}{c}{\textbf{Accepted-set nMAE} $\downarrow$}
                       & \multirow{2}{*}{\textbf{ID Violations}}                                                                                                   \\
    \cmidrule(lr){2-3}\cmidrule(lr){4-5}\cmidrule(lr){6-7}
                       & ID                                                              & OOD            & ID    & OOD   & ID    & OOD   &       \\
    \midrule
    Qwen3.5-0.8B
                       & 0.354                                                           & 0.412
                       & 0.362                                                           & 0.274
                       & 0.164                                                           & 0.219
                       & 0/300                                                                                                                    \\

    \textbf{Qwen3.5-2B-Inst. (reference)}
                       & \textbf{0.313}                                                  & \textbf{0.351}
                       & \textbf{0.407}                                                  & \textbf{0.311}
                       & \textbf{0.145}                                                  & \textbf{0.181}
                       & \textbf{0/300}                                                                                                           \\

    Qwen3.5-4B         & 0.278                                                           & 0.309          & 0.446 & 0.348 & 0.128 & 0.158 & 0/300 \\

    \addlinespace
    Llama-3.2-1B-Inst.
                       & 0.367                                                           & 0.428
                       & 0.338                                                           & 0.251
                       & 0.173                                                           & 0.224
                       & 0/300                                                                                                                    \\

    Llama-3.2-3B-Inst. & 0.294                                                           & 0.328          & 0.423 & 0.326 & 0.138 & 0.169 & 0/300 \\

    \addlinespace
    Gemma-3-1B-IT
                       & 0.375                                                           & 0.419
                       & 0.325                                                           & 0.239
                       & 0.177                                                           & 0.218
                       & 0/300                                                                                                                    \\

    Gemma-3-4B-IT      & 0.282                                                           & 0.316          & 0.437 & 0.340 & 0.131 & 0.166 & 0/300 \\
    \bottomrule
  \end{tabular}
  \end{adjustbox}
  \caption{Complete backbone-model comparison. All rows use the reference CARS setting ($|\Mcal|=48$, $b=0.30$, $\alpha=0.10$, and $\rho_{\mathrm{cal}}=5\%$). Acceptance rates are pooled over B-space records; accepted-set nMAE is Macro-4 over the four ordinal datasets. Boldface denotes the reference backbone.}
  \label{tab:backbones-full}
\end{table*}

\subsection{Audit Size, Risk Budget, and Significance Level}
\label{app:rhocal-grid}

Unless otherwise stated, the risk target in this section is the B-space ID
population $\mathcal B_{\mathrm{ID}}$, which contains 36,866 records; the
random-audit population in the main paper is its set of A-space parent units
$\mathcal U_{\mathrm{ID}}$, with size $N\approx7,000$. Given the current parent
population, $\ncal$ is computed as
\[
  \ncal=\left\lceil\rho_{\mathrm{cal}}N\right\rceil.
\]
If deployment instead begins with a fixed integer annotation budget, one may
first specify $\ncal$ and then report the realized fraction $\ncal/N$; the two
conventions differ only because of the ceiling operation. The reference setting
is
\[
  \rho_{\mathrm{cal}}=5\%,
  \qquad
  \ncal
  =\lceil0.05\times7,000\rceil
  =350.
\]
Under the reference setting, these 350 sampled parent units expand to about 1,843
B-space records on average. This number depends on the composition of the sampled parent
units and is not a sample size obtained by independently sampling B-space
records. If the target population changes, $\ncal$ must be recomputed using the
corresponding $N$, and the resulting number of expanded records must also be
recorded.

\begin{figure*}[tp]
  \centering
  \includegraphics[width=0.90\textwidth]{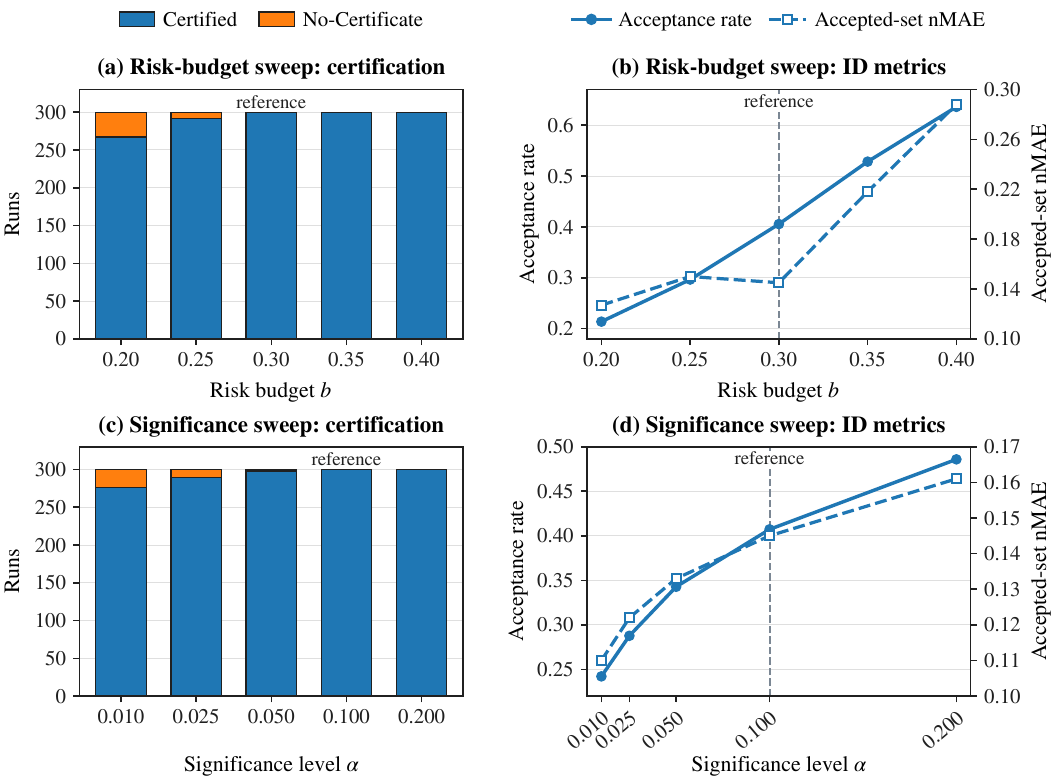}
  \caption{%
    Sensitivity to the risk budget $b$ and significance level $\alpha$.
    Panels (a) and (c) report certification and No-Certificate counts
    over 300 resplits. Panels (b) and (d) report ID acceptance rate and
    accepted-set nMAE. Dashed vertical lines mark the reference settings
    $b=0.30$ and $\alpha=0.10$. All evaluated settings have $0/300$
    ID violations.
  }
  \label{fig:b-alpha-grid}
\end{figure*}

\paragraph{Monotonic trends.}
Across the reported risk-budget grid, increasing $b$ raises the ID acceptance
rate from $0.214$ at $b=0.20$ to $0.635$ at $b=0.40$. The number of successful
certifications increases from 267/300 to 300/300. Accepted-set nMAE changes
nonmonotonically because modifying $b$ may alter both the selected
configuration and the certified threshold.

Increasing $\alpha$ lowers the required evidential threshold. The ID acceptance
rate increases from $0.242$ at $\alpha=0.010$ to $0.486$ at $\alpha=0.200$,
while the number of successful certifications increases from 276/300 to
300/300. All evaluated settings record $0/300$ ID violations; this is an
empirical result for the reported grid and does not rule out violations under
settings outside the grid.

When $b=0.20$, the reference fraction $\rho_{\mathrm{cal}}=5\%$ yields 267/300 successful
certifications, or $89.0\%$. When
$\alpha=0.05$, the same audit fraction yields 298/300 successful
certifications. The setting $|\Mcal|=96$ also achieves 300/300 successful
certifications. Other audit fractions have not been evaluated for these
settings.

Because the calibration size satisfies
\[
  \ncal = \left\lceil \rho_{\mathrm{cal}} N \right\rceil,
\]
the number of parent-unit steps in the e-value procedure grows linearly
with the parent-population size $N$. The actual number of revealed
B-space labels additionally depends on the expansion count of each
sampled parent unit and should therefore be reported separately from
$\ncal$. Exact
requirements should be determined through a pilot calibration-fraction
grid tailored to the deployment population.

\section{OOD Diagnostics}
\label{app:ood-diag}

\subsection{Per-Dataset OOD Breakdown}
\label{app:ood-breakdown}

Table~\ref{tab:ood-full} reports per-dataset results under the ID condition and
three OOD conditions.

\begin{table*}[tp]

      \centering

      \small

      \setlength{\tabcolsep}{3.5pt}

      \renewcommand{\arraystretch}{1.08}

      \begin{adjustbox}{max width=\textwidth}

            \begin{tabular}{@{}llcccc@{}}

                  \toprule

                  \textbf{Dataset}

                   & \textbf{Condition}

                   & \textbf{Acceptance Rate} $\uparrow$

                   & \textbf{Accepted-Set Metric}

                   & \textbf{Spearman} $\uparrow$

                   & \textbf{OOD Exceedances}                                              \\

                  \midrule

                  \multirow{4}{*}{LongJudgeBench}

                   & ID                                  & 0.392 & 0.152 nMAE & 0.648 & -- \\

                   & Domain-OOD                          & 0.348 & 0.165 nMAE & 0.592

                   & \viol{35}{300}{0.083, 0.159}                                          \\

                   & Task-OOD                            & 0.335 & 0.176 nMAE & 0.561

                   & \viol{42}{300}{0.103, 0.184}                                          \\

                   & Joint-OOD                           & 0.302 & 0.195 nMAE & 0.548

                   & \viol{58}{300}{0.150, 0.243}                                          \\

                  \midrule

                  \multirow{4}{*}{RuVerBench}

                   & ID                                  & 0.421 & 0.812 BAcc & --    & -- \\

                   & Domain-OOD                          & 0.305 & 0.748 BAcc & --

                   & \viol{45}{300}{0.112, 0.196}                                          \\

                   & Task-OOD                            & 0.331 & 0.765 BAcc & --

                   & \viol{38}{300}{0.091, 0.170}                                          \\

                   & Joint-OOD                           & 0.289 & 0.741 BAcc & --

                   & \viol{52}{300}{0.132, 0.221}                                          \\

                  \midrule

                  \multirow{4}{*}{FLASK}

                   & ID                                  & 0.401 & 0.143 nMAE & 0.671 & -- \\

                   & Domain-OOD                          & 0.310 & 0.158 nMAE & 0.611

                   & \viol{52}{300}{0.132, 0.221}                                          \\

                   & Task-OOD                            & 0.301 & 0.172 nMAE & 0.622

                   & \viol{40}{300}{0.097, 0.177}                                          \\

                   & Joint-OOD                           & 0.272 & 0.181 nMAE & 0.568

                   & \viol{76}{300}{0.205, 0.307}                                          \\

                  \midrule

                  \multirow{4}{*}{BiGGen-Bench}

                   & ID                                  & 0.366 & 0.158 nMAE & 0.629 & -- \\

                   & Domain-OOD                          & 0.331 & 0.198 nMAE & 0.585

                   & \viol{43}{300}{0.106, 0.188}                                          \\

                   & Task-OOD                            & 0.301 & 0.205 nMAE & 0.540

                   & \viol{47}{300}{0.117, 0.203}                                          \\

                   & Joint-OOD                           & 0.282 & 0.215 nMAE & 0.525

                   & \viol{70}{300}{0.187, 0.285}                                          \\

                  \midrule

                  \multirow{4}{*}{Prometheus}

                   & ID                                  & 0.413 & 0.127 nMAE & 0.704 & -- \\

                   & Domain-OOD                          & 0.338 & 0.159 nMAE & 0.612

                   & \viol{30}{300}{0.068, 0.140}                                          \\

                   & Task-OOD                            & 0.320 & 0.171 nMAE & 0.609

                   & \viol{36}{300}{0.085, 0.162}                                          \\

                   & Joint-OOD                           & 0.312 & 0.177 nMAE & 0.603

                   & \viol{49}{300}{0.123, 0.210}                                          \\

                  \bottomrule

            \end{tabular}

      \end{adjustbox}

      \caption{Per-dataset breakdown under ID and OOD conditions. The four ordinal datasets use nMAE, whereas RuVerBench uses descriptive BAcc. Metrics are averaged over 300 resplits on the corresponding unaudited evaluation records. OOD exceedances count the number of resplits, among the 300 conducted, in which the risk over the full OOD subpopulation exceeds $b=0.30$, with 95\% Clopper--Pearson intervals reported in parentheses.}

      \label{tab:ood-full}

\end{table*}

\paragraph{Per-dataset OOD summary.}
We average over the three distribution shifts within each dataset. The
acceptance rates for LongJudgeBench, RuVerBench, FLASK, BiGGen-Bench, and
Prometheus are $0.328$, $0.308$, $0.294$, $0.305$, and $0.323$, respectively.
The corresponding accepted-set nMAE values for the four ordinal datasets are
$0.179$, $0.170$, $0.206$, and $0.169$; the OOD balanced accuracy for
RuVerBench is $0.751$. The OOD Spearman values for the four ordinal datasets
are $0.567$, $0.600$, $0.550$, and $0.608$, respectively.
Table~\ref{tab:ood-shift-summary} additionally reports OOD results aggregated
by shift condition.

\paragraph{Condition-level aggregation weights.}
The per-dataset table provides condition-level acceptance rates, nMAE values,
and Spearman correlations; weighted F1 is obtained from the same result ledger.
Condition-level acceptance rates (including the reported ID summary of $0.407$
and the OOD rows in Table~\ref{tab:ood-shift-summary}) are fixed-weight
summaries that aggregate the per-dataset means in Table~\ref{tab:ood-full}
using the scale-matched B-space target record counts
$(544, 491, 15{,}201, 639, 19{,}991)$ (total $36{,}866$). This fixed-weight
aggregation is distinct from averaging per-resplit pooled remainder acceptance
directly, because both the realized unaudited record counts per dataset and the
selected rule can vary across parent-level SRSWOR draws. Accepted-set
nMAE, Spearman, and weighted F1 are aggregated as equal-weight Macro-4 averages
over the four ordinal datasets. RuVerBench BAcc is reported separately;
Macro-4 includes only the four ordinal datasets.

\begin{table}[t]
  \centering
  \small
  \setlength{\tabcolsep}{3pt}
  \renewcommand{\arraystretch}{1.12}
  \begin{adjustbox}{max width=\columnwidth}
  \begin{tabular}{@{}lcccc@{}}
    \toprule
    \textbf{Condition}
      & \makecell{\textbf{Accept.}\\\textbf{rate} $\uparrow$}
      & \makecell{\textbf{Accepted}\\\textbf{nMAE} $\downarrow$}
      & \makecell{\textbf{Spearman /}\\\textbf{weighted F1} $\uparrow$}
      & \makecell{\textbf{Exceedances}\\\textbf{[95\% CI]}} \\
    \midrule

    Domain OOD
      & 0.326
      & 0.170
      & 0.600 / 0.701
      & \makecell{37/300\\{[0.088, 0.166]}} \\

    Task OOD
      & 0.312
      & 0.181
      & 0.583 / 0.690
      & \makecell{45/300\\{[0.112, 0.196]}} \\

    Joint OOD
      & 0.295
      & 0.192
      & 0.561 / 0.670
      & \makecell{61/300\\{[0.159, 0.253]}} \\

    \midrule
    \textbf{Macro average}
      & \textbf{0.311}
      & \textbf{0.181}
      & \textbf{0.581 / 0.687}
      & \textbf{0.159} \\

    \bottomrule
  \end{tabular}
  \end{adjustbox}

  \caption{%
    OOD stress tests using the fixed ID rule. Condition-level acceptance
    rates are weighted averages of the per-dataset means in
    Table~\ref{tab:ood-full} using the fixed B-space target record counts
    $(544, 491, 15{,}201, 639, 19{,}991)$; accepted-set nMAE, Spearman,
    and weighted F1 are equal-weight Macro-4 averages over the four
    ordinal datasets. Paired entries report Spearman/weighted F1.
    Exceedance counts are computed from pooled full-population OOD risk,
    with two-sided 95\% Clopper--Pearson intervals. The final Macro
    average row reports the equal-weight mean across the three OOD shift
    conditions (Domain-OOD, Task-OOD, and Joint-OOD).
  }
  \label{tab:ood-shift-summary}
\end{table}

\subsection{Degradation Analysis}
\label{app:degradation}

\paragraph{Aggregate degradation.}
Across the five datasets, moving from ID evaluation to OOD$_{\mathrm{macro}}$
produces the following changes:

\begin{itemize}[nosep,leftmargin=*]
      \item The pooled acceptance rate decreases from $0.407$ to $0.311$, an absolute
            decrease of $0.096$ and a relative decrease of $23.6\%$.

      \item Descriptive Macro-4 accepted-set nMAE increases from $0.145$ to $0.181$, an
            absolute increase of $0.036$ and a relative increase of $24.8\%$. These are
            descriptive metrics; the formal certificate controls the pooled-risk upper
            bound $b=0.30$ over the full finite ID population.

      \item Macro-4 Spearman correlation decreases from $0.663$ to $0.581$, and weighted F1
            decreases from $0.748$ to $0.687$.

      \item The mean OOD risk-exceedance rate across Domain-OOD, Task-OOD, and Joint-OOD is
            $15.9\%$. The ID certificate applies only to the ID population; these OOD
            exceedances lie outside its scope.
\end{itemize}

Joint-OOD shows the largest degradation. Its pooled acceptance rate is $0.295$,
below $0.326$ for Domain-OOD and $0.312$ for Task-OOD. Its Macro-4 accepted-set
nMAE is $0.192$, Spearman correlation is $0.561$, and weighted F1 is $0.670$.
In 61/300 resplits, the pooled accepted-set risk over the full OOD population
exceeds $b=0.30$.

\paragraph{When does degradation become severe?}
The current results show three main patterns:

\begin{enumerate}[nosep,leftmargin=*]
      \item \textbf{Joint shifts are the most difficult.}
            Joint-OOD has the lowest acceptance rate, Spearman correlation, and weighted F1, together with the highest nMAE and exceedance frequency.

      \item \textbf{The magnitude of degradation varies across datasets.}
            Among the ordinal datasets, FLASK shows the largest
acceptance-rate decrease, from $0.401$ to $0.294$.
For nMAE, BiGGen-Bench and Prometheus show the largest
increases, from $0.158$ to $0.206$ and from $0.127$ to
$0.169$, respectively.

      \item \textbf{Binary evaluation also degrades under distribution shift.}
            For RuVerBench, the acceptance rate decreases from $0.421$ to $0.308$, while balanced accuracy decreases from $0.812$ to $0.751$.
\end{enumerate}

\paragraph{Practical guidance.}
If the deployment population differs materially from the certified ID
population:

\begin{itemize}[nosep,leftmargin=*]
      \item The acceptance rate should be monitored, because a persistent decline indicates
            that the fixed ID rule is routing more samples to downstream processing.

      \item A lower acceptance rate is operationally more conservative; however, OOD risk
            remains uncertified.

      \item A systematic population shift should trigger recertification using a new audit
            sample drawn from the new deployment population.

      \item Acceptance-rate monitoring should be combined with direct quality audits,
            because acceptance rate alone does not identify OOD risk.
\end{itemize}

\subsection{Ranking Quality at Matched Coverage}
\label{app:matched-cov}

\begin{figure}[t]
  \centering
  \includegraphics[width=0.95\columnwidth]{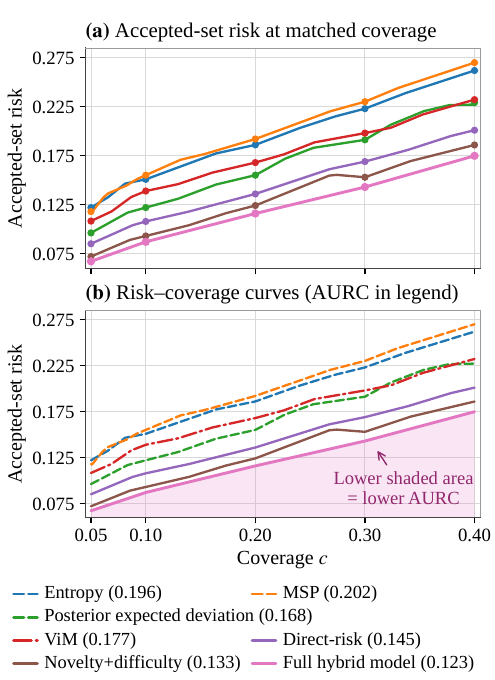}
  \caption{%
    Matched-coverage risk for the seven confidence scores. Panel (a)
    shows accepted-set risk across coverage levels, and panel (b) shows
    the corresponding risk--coverage curves, with AURC reported in the
    legend. Lower values are better.
  }
  \label{fig:risk-coverage}
\end{figure}

\begin{figure}[t]
  \centering
  \includegraphics[width=0.95\columnwidth]{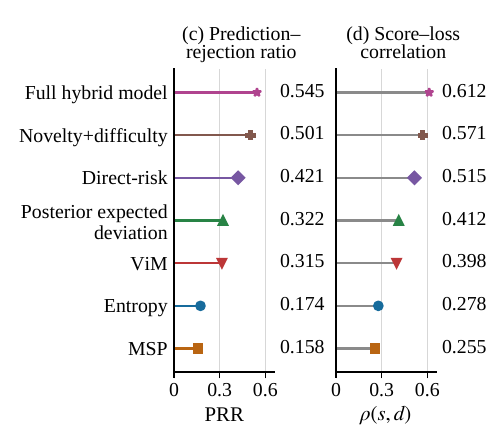}
  \caption{%
    Ranking quality of the seven confidence scores. Panel (c) reports the
    prediction--rejection ratio (PRR), and panel (d) reports the
    correlation $\rho(s,d)$ between the risk score and observed loss.
    Higher values are better.
  }
  \label{fig:score-quality}
\end{figure}
Figure~\ref{fig:risk-coverage} reports accepted-set risk and risk--coverage
curves, and Figure~\ref{fig:score-quality} reports PRR and score--loss
correlation. The full hybrid model achieves the lowest accepted-set risk at every reported
coverage level. Its risk increases from $0.067$ at $c=0.05$ to $0.175$ at
$c=0.40$, while remaining below novelty+difficulty and direct-risk.

The full hybrid model also achieves the lowest AURC ($0.123$), the highest PRR
($0.545$), and the highest correlation ($0.612$). At fixed coverage, the hybrid
score prioritizes lower-loss samples. Component-level comparisons are provided
in Appendix~\ref{app:confidence-score-ablation}.

\section{Additional Analyses}
\label{app:additional}

\subsection{SCoRE-SDR Native-Interface Baseline}
\label{app:score-violation}

We evaluate SCoRE-SDR
\citep{bai2026conformalselectivepredictiongeneral}
through its native interface on the same task records and fixed judge
predictions. Its reported metrics provide an operational baseline, although
its native certificate differs from the CARS configuration-level guarantee.
The SCoRE-SDR results therefore do not enter the proof of CARS validity.

\subsection{Paired-Resplit Aggregation Convention}
\label{app:paired-resplit-summary}

Each paired unit is an ordered SRSWOR resplit of A-space parent units under
the same seed. Its B-space expansion is determined by the sampled parents.
All methods within a resplit therefore use the same target population,
sampled parent units, and corresponding B-space child records.

Table~\ref{tab:paired-id-rate-summary} reports unconditional ID
acceptance-rate point estimates across $R=300$ paired resplits, with
\mbox{No-Certificate} counted as zero. The CARS estimate is $0.407$ in
all comparisons, and Difference denotes CARS minus the comparison method.
These are descriptive point-estimate comparisons under the shared resplit
schedule.

\begin{table}[t]
  \centering
  \small
  \setlength{\tabcolsep}{3pt}
  \renewcommand{\arraystretch}{1.08}

  \begin{tabular}{@{}p{0.62\columnwidth}cc@{}}
    \toprule
    \textbf{Comparison method}
      & \textbf{Rate}
      & \textbf{Difference} \\
    \midrule

    Flat $(m,\lambda)$-wise e-Bonferroni + WSR
      & 0.205
      & $+0.202$ \\

    Validation-Wt.\ e-Bonferroni + WSR
      & 0.331
      & $+0.076$ \\

    Fixed Hybrid + WSR
      & 0.246
      & $+0.161$ \\

    Within-Family Oracle + WSR
      & 0.438
      & $-0.031$ \\

    \bottomrule
  \end{tabular}

  \caption{%
    Unconditional ID acceptance-rate estimates over 300 paired resplits.
    The CARS estimate is $0.407$, and Difference denotes CARS minus the
    comparison method. The oracle uses post hoc target labels and is
    included only as a controlled upper-bound comparison.%
  }
  \label{tab:paired-id-rate-summary}
\end{table}

\subsection{Confound Audit}
\label{app:confound}

Confidence scores trained from hidden representations may primarily learn
\emph{task format}. For example, representations for coding tasks may differ
systematically from those for open-ended writing tasks, and their error rates
may also differ. If the score depends mainly on format, its in-distribution
ranking performance may fail to transfer to a new format.

\paragraph{Residualization procedure.}
This step is a post hoc diagnostic and is not part of the deployment
pipeline. We residualize representation features with respect to the
following potential confounds and then refit the confidence model on the
residuals:

\begin{enumerate}[nosep,leftmargin=*]
  \item \textbf{Dataset identity}: one-hot encoding of the source benchmark.
  \item \textbf{Number of choices}: the number of possible ratings, such as
        binary and five-point ratings.
  \item \textbf{Response length}: the logarithm of the token count in the
        judged response.
  \item \textbf{Template}: categorical indicators for the evaluation
        template or rubric structure.
  \item \textbf{Truncation}: a binary indicator of whether the input was
        truncated.
  \item \textbf{Score format}: the method used to extract the score.
\end{enumerate}

For the confound design matrix $W$, we compute
\[
  z_{\perp}
  =
  z - W W^{+} z,
\]
where $W^{+}$ denotes the Moore--Penrose pseudoinverse of $W$ (equivalently,
orthogonal projection onto the orthogonal complement of $\operatorname{col}(W)$
via SVD least squares, which remains well-defined when categorical indicators
such as dataset identity, number of choices, and template are collinear), and
refit the confidence model using $z_{\perp}$.

\paragraph{Confound-audit results.}
The full hybrid representation achieves a risk--loss correlation of
$0.612$ and certified coverage of $0.246$. After removing all listed
confounds and refitting the confidence model, these values decrease
moderately to $0.552$ and $0.221$, respectively. By contrast, a model
using only the confounds achieves a correlation of $0.176$ and coverage
of $0.058$.

These results indicate that the measured task-format variables explain
part of the predictive signal, while the hidden representations retain
substantial information for ranking and certification beyond those
confounds.

\subsection{Validity Simulation}
\label{app:validity-sim}

To check the theoretical configuration-family error-rate guarantee, we
construct a boundary-null simulation. Every positive-coverage
configuration--threshold pair has true risk $b=0.30$. This simulation is
independent of the reported benchmark experiments.

\paragraph{Setup.}
\begin{itemize}[nosep,leftmargin=*,beginpenalty=10000]

  \item Construct a simulated population with
        $N_{\mathrm{sim}}^{A}=7{,}000$ synthetic parent units, each having
        exactly one synthetic B-space record with $d_i=b$. Thus, the
        selective risk of every positive-coverage acceptance set equals
        $b$. This is a flat special case of the parent--child design and is
        independent of the empirical expansion ledger.

  \item Run exactly $B=1{,}000$ mutually independent ordered SRSWOR samples,
        each of size
        \[
          n_{\mathrm{audit}}^{A,\mathrm{sim}}
          =
          \left\lceil
          \rho_{\mathrm{cal}}N_{\mathrm{sim}}^{A}
          \right\rceil
          =
          \lceil0.05\times7{,}000\rceil
          =
          350.
        \]

  \item Execute the full CARS certification procedure for each sample,
        including 48 configuration trajectories, each with at most 8
        ordered thresholds.

  \item Record whether any positive-coverage pair is certified. Under the
        boundary null, this constitutes a configuration-family-level false
        rejection.

\end{itemize}

\paragraph{Simulation results.}
\begin{itemize}[nosep,leftmargin=*]
  \item Empirical FWER: $0/1{,}000=0.000$.
  \item One-sided 95\% Clopper--Pearson upper bound: $0.00299$.
  \item Theoretical target: at most $\alpha=0.10$.
\end{itemize}

No false rejections are observed across the 1,000 independent
simulation runs. The one-sided 95\% confidence upper bound
is $0.00299$, below the target $\alpha=0.10$.
This simulation is a finite diagnostic only; the formal
guarantee follows from Appendix~\ref{app:proof-thm}.

\paragraph{Clustered empirical check.}
The empirical benchmark runs exercise the clustered version of the
procedure. Each of the 300 reference audits samples 350 A-space parent
units and then reveals all corresponding B-space children. On average,
these parents expand to about 1,843 B-space records.

The reference setting certifies in 300/300 resplits with 0/300 ID
violations. The sensitivity grids
also report 0/300 ID violations across the evaluated
risk-budget, significance-level, and backbone settings
(Table~\ref{tab:backbones-full} and
Figure~\ref{fig:b-alpha-grid}).

These empirical checks do not replace the proof, but they confirm that the
reported implementation follows the same parent-sampled, record-risk
reduction described in Appendix~\ref{app:proofs}.

\paragraph{Unit tests.}
Alongside the population-level simulation, the implementation maintains the
following invariant checks:

\begin{enumerate}[nosep,leftmargin=*]

  \item Verify that every sample satisfies $d_i\in[0,1]$, as required by
        Assumption~(A1).

  \item Skip testing and deployment when $\cov(\lambda)=0$; retain the empty
        rule only as an accounting sentinel.

  \item Verify that the truncated $q_t\in[0,1]$.

  \item Verify $0\le\kappa_t\le1/(1-q_t)$ so that all betting factors remain
        nonnegative.

  \item Verify that capital computed with \texttt{log1p} agrees with the
        direct-product form within numerical precision.

  \item Verify that every trajectory stops at the first non-rejection.

\end{enumerate}
\section{Reproducibility}
\label{app:reproducibility}

This section documents the execution environment, random seeds, frozen
hyperparameters, and runtimes required to reproduce the experiments.
Predictions, losses, and descriptive metrics are reproduced at the expanded
B-space-record level, whereas the ordered SRSWOR audit is reproduced at the
A-space-parent level. The reference target population contains
$N\approx7{,}000$ parent units and 36,866 B-space records. Training,
validation, audit, and OOD assignments are frozen before any target audit
labels are accessed.

\subsection{Compute Resources}
\label{app:compute}

Table~\ref{tab:compute} summarizes the hardware and runtime of the reference
operating point. Representation extraction caches hidden states from all
required layers through shared forward passes. The resulting cache is reused
by all prediction heads and confidence-score models.

\begin{table}[t]
    \centering
    \small
    \setlength{\tabcolsep}{4pt}
    \renewcommand{\arraystretch}{1.08}
    \begin{tabular}{@{}p{0.46\columnwidth}p{0.46\columnwidth}@{}}
        \toprule
        \textbf{Resource} & \textbf{Specification} \\
        \midrule
        Operating system
          & Ubuntu 22.04 LTS \\
        GPU
          & 1$\times$ NVIDIA A100 80GB PCIe \\
        CPU / host memory
          & AMD EPYC 7543 / 512GB \\
        Peak GPU memory
          & 62.8 GB \\
        Representation cache
          & 18.7 GB \\
        Evaluated backbones
          & 7 \\
        \addlinespace
        Representation extraction
          & 2.10 hours \\
        Prediction-head training
          & 1.02 hours \\
        Score-model training
          & 0.86 hours \\
        Certification, 300 resplits
          & 0.058 hours \\
        \textbf{Total per backbone}
          & \textbf{4.04 hours} \\
        Approximate total wall time
          & 28.3 hours \\
        \bottomrule
    \end{tabular}
    \caption{Compute budget for the reference setting
    ($|\Mcal|=48$, $L=8$, and $T=384$). The same representation
    cache is shared across prediction heads and confidence-score
    families.}
    \label{tab:compute}
\end{table}

The execution environment uses Ubuntu 22.04 LTS, Python 3.11.9,
PyTorch 2.6.0, Transformers 4.52.4, NumPy 2.2.6, SciPy 1.17.0,
and scikit-learn 1.7.0. The GPU environment uses CUDA 12.4 and
driver version 550.54. Backbone inference uses bfloat16,
prediction-head fitting uses float32, and statistical reductions
use float64.

\subsection{Random Seeds and Data Splits}
\label{app:seeds}

Data partitions are fixed by the supplied split manifests. Model and
confidence-score fitting use the base seed 42, with deterministic
component- and fold-specific offsets where required. Certification sampling
uses a separate frozen schedule of 300 audit seeds beginning at 2027, so
model fitting and audit resampling can be reproduced independently.

\paragraph{Group-stratified splitting.}
All expanded records sharing the same native \texttt{base\_id} are assigned
to the same training, validation, target, outer-fold, and inner-fold
partitions.

\paragraph{Cross-fitting.}
Prediction heads use five grouped outer folds. Direct-risk and hybrid
confidence-score models use five grouped inner folds within each outer
training partition.

\paragraph{Model fitting.}
Model and confidence-score fitting use the base seed 42. Components requiring
separate random streams use deterministic offsets from this base seed for
their corresponding folds and fitting stages.

\paragraph{Certification resplits.}
The fixed training pipeline is evaluated with $R=300$ ordered SRSWOR
parent-unit audit samples. Resplit $r$ first samples $\ncal=350$ parent
units and then reveals all corresponding B-space child records. The frozen
audit-seed schedule is
\[
    s_r = 2027 + (r-1),
    \qquad r=1,\ldots,300.
\]
The first three seeds are 2027, 2028, and 2029, and the final seed is 2326.
The complete schedule is stored in
\texttt{configs/seed\_schedule.json}.

\paragraph{Threshold grids.}
Each configuration uses at most 8 deterministic quantiles of its training
scores. Thresholds are frozen, before any target audit labels are accessed,
from the most restrictive to the least restrictive setting.
Table~\ref{tab:threshold-grid-spec} gives the complete frozen rules.

\begin{table}[t]
    \centering
    \footnotesize
    \setlength{\tabcolsep}{3.5pt}
    \renewcommand{\arraystretch}{1.12}
    \begin{tabular}{@{}>{\raggedright\arraybackslash}p{0.31\columnwidth}>{\raggedright\arraybackslash}p{0.64\columnwidth}@{}}
        \toprule
        \textbf{Item} & \textbf{Frozen rule} \\
        \midrule

        \makecell[l]{Number of\\thresholds}
          & At most 8 per configuration track. \\

        Quantile levels
          & Training-score quantiles
            $\{0.10,0.20,\ldots,0.80\}$. \\

        Quantile estimator
          & NumPy linear estimator
            (Hyndman--Fan type 7), using training scores only. \\

        Score direction
          & Lower score means lower risk;
            $\lambda$ accepts records satisfying $s_i\le\lambda$. \\

        Testing order
          & Increasing $\lambda$, from most to least restrictive. \\

        Tie handling
          & Boundary records are accepted; ties are not randomly split. \\

        Duplicate thresholds
          & Duplicates are merged before freezing;
            $|\Lambda_m|\le8$, with 8 retained in the reference run. \\

        \makecell[l]{Empty\\acceptance set}
          & If $\cov_m(\lambda)=0$, the pair is logged but excluded
            from deployment and from $\Ccert$. \\

        \makecell[l]{Equal-coverage\\tie-break}
          & Within a track, the smaller, more restrictive $\lambda$ is
            preferred; across configurations, ties are resolved by
            descending lexicographic candidate ID. \\

        \bottomrule
    \end{tabular}
    \caption{Threshold-grid rules frozen before target audit labels are
    accessed. These rules are consistent with the $L=8$ runtime
    configuration.}
    \label{tab:threshold-grid-spec}
\end{table}

The 300 resplits alter only the ordered parent-unit audit sample and its
expanded B-space record set. Prediction and confidence models are not
retrained. Within each resplit, all certification methods reuse the same
target population, sampled parent units, and B-space expansion; differences
therefore arise only from their score constructions and certification rules.

All repeated empirical ID and OOD results use $R=300$. The 1,000 SRSWOR
repetitions in Appendix~\ref{app:validity-sim} are used only for the synthetic
boundary-null simulations and do not replace or extend the repetition count
of any empirical experiment.

An empty acceptance set is vacuously safe in the abstract analysis. In the
implementation, however, it is retained only as a zero-coverage bookkeeping
sentinel. It is not deployed and does not count as a positive-coverage
certificate.

\subsection{Hyperparameter Summary}
\label{app:hyperparams}

Table~\ref{tab:hyperparams} reports the frozen reference hyperparameters.
Data-population counts are given separately in
Tables~\ref{tab:count-reconciliation} and~\ref{tab:a-to-b-expansion-split}.

\begin{table}[t]
    \centering
    \scriptsize
    \setlength{\tabcolsep}{3pt}
    \renewcommand{\arraystretch}{1.08}
    \begin{adjustbox}{max width=\columnwidth}
    \begin{tabular}{@{}>{\raggedright\arraybackslash}p{0.26\columnwidth}
                        >{\raggedright\arraybackslash}p{0.35\columnwidth}
                        >{\raggedright\arraybackslash}p{0.33\columnwidth}@{}}
        \toprule
        \textbf{Parameter} & \textbf{Value} & \textbf{Role} \\
        \midrule
        $b$ & 0.30 & Risk budget \\
        $\alpha$ & 0.10 & Failure probability \\
        $\rho_{\mathrm{cal}}$ & 5\% & Audit fraction \\
        $N$ & $\approx7{,}000$ & ID population \\
        $\ncal$ & 350 & Audit size \\
        $|\Mcal|$ & 48 & Family-size cap \\
        $L$ & 8 & Thresholds per track \\
        $T$ & 384 & Flat configuration--threshold pairs \\
        $\kappa_t$ & Adaptive, $\kappa_t\in[0,1/(1-q_t)]$, uses only the first $t-1$ draws & Betting fraction \\
        $R$ & 300 & Empirical resplits \\
        $K_{\mathrm{outer}}$ & 5 & Outer folds \\
        $K_{\mathrm{inner}}$ & 5 & Inner folds \\
        Model seed & 42 & Base fitting seed \\
        Audit seed & 2027 & First of 300 audit seeds \\
        \addlinespace
        \multicolumn{3}{@{}l}{\textit{Validation quality gates}} \\
        $\Delta\nMAE$ & $\le0.01$ & Validation gate \\
        $\Delta$QWK & $\ge-0.02$ & Ordinal gate \\
        \addlinespace
        \multicolumn{3}{@{}l}{\textit{Prediction heads}} \\
        Logistic & $C=0.1$; 500 iterations & Cross-entropy \\
        CORAL & L-BFGS-B; 500 iterations & Ordinal BCE; $L_2=10^{-5}$ \\
        MLP & 64 hidden units; no dropout & LR $10^{-3}$; 50 epochs \\
        SVM+Platt & RBF; $C=0.1$; $\gamma=\mathrm{scale}$ & Internal Platt scaling \\
        \addlinespace
        \multicolumn{3}{@{}l}{\textit{Confidence-score models}} \\
        ViM rank & 64 & Residual subspace \\
        Direct-risk & Ridge; $\alpha=1$ & Five-fold OOF regression \\
        Hybrid PCA dimension & 48 & Representation compression \\
        Additional features & 5 & Posterior, ViM, and OOF risk \\
        Spline construction & 5 quantile knots & Linear-plus-hinge basis \\
        Hybrid-additive penalty & $10^{-4}$ & Coefficient regularization \\
        Hybrid-GBDT & 100 trees; depth 2; LR 0.05 & Nonlinear interactions \\
        \bottomrule
    \end{tabular}
    \end{adjustbox}
    \caption{Frozen hyperparameters for the reference experiment.}
    \label{tab:hyperparams}
\end{table}

\subsection{Runtime Scaling}
\label{app:runtime}

Given frozen scores, thresholds, and parent-unit audit samples, the
worst-case complexity of the certification recursion in one resplit is
$O(|\Mcal|L\ncal)$. If parent-unit aggregates have not been cached, the
B-space records expanded from the sampled parents are first scanned. This
preprocessing does not increase the number of sampling steps in the capital
process.

The Flat baseline evaluates
$T=\sum_{m\in\Mcal}|\Lambda_m|$ configuration--threshold pairs. Under the
reference setting, each of the 48 tracks contains 8 thresholds, giving
$T=384$. CARS may evaluate fewer pairs because testing within a track
stops at the first non-rejection.

All 300 reference certification resplits require 0.058 hours, or
approximately 3.48 minutes. The average runtime per resplit is therefore
\[
    \frac{0.058\times3600}{300}\approx0.70\ \text{seconds}.
\]
All methods, configurations, and thresholds within a resplit reuse the same
ordered parent-unit audit sample and B-space expansion.

Representation extraction requires 2.10 hours. Once the hidden states are
cached, this cost no longer depends on the number of prediction heads or
confidence-score families. At $|\Mcal|=48$, prediction-head fitting requires
1.02 hours, score-model fitting requires 0.86 hours, and certification
requires 0.058 hours. The exact stage sum is
\[
    2.100+1.020+0.860+0.058=4.038\ \text{hours},
\]
reported as 4.04 hours after rounding.

After the shared representation pass, runtime grows approximately linearly
with the number of configuration tracks. Only representation extraction uses
the GPU; prediction-head fitting, score-model fitting, and certification run
on the CPU using cached hidden states. The frozen layer manifest and batched
extraction schedule are identical across the family-size sweep, so both
representation time and peak GPU memory remain constant.

\subsection{Code Availability}
\label{app:code}

We have released the code. For details, see the project page at
\url{https://hidden-confidence.github.io/}. The release package
will contain a locked environment, run configurations, dataset and split
manifests, the OOD split manifest, the resolved-layer manifest, the candidate
configuration-family manifest, the prompt and parser manifest, the
prediction-head ablation ledger, the namespaced seed schedule, and scripts
for reproducing all reported tables and figures.

The prompt manifest will record the frozen prompt bundle, rendering order,
decoding settings, parser specification, rendered-prompt hash, raw-output
hash, parser status, parsed score, and failure code for every prediction row.
The OOD manifest will include at least the fields reported in
Table~\ref{tab:ood-split-manifest}.

The prediction-head ablation ledger will record the head, dataset or macro
identifier, ID full-population nMAE, ID acceptance rate, ID accepted-set
nMAE, and number of successful certifications, together with the
corresponding Joint-OOD full-population nMAE, acceptance rate, and
accepted-set nMAE.

\paragraph{Representation extraction.}
The release will register hooks at the resolved layers of each frozen
backbone and cache all required hidden representations through shared
forward passes.

\paragraph{Prediction-head training.}
Prediction heads are trained via logistic regression, CORAL, MLP, and
SVM+Platt within a unified grouped cross-fitting interface.

\paragraph{Score construction.}
Confidence scores are constructed from posterior, ViM, direct-risk,
hybrid-additive, and hybrid-GBDT models, including nested out-of-fold error
features.

\paragraph{Certification.}
Certification relies on numerically stable NumPy implementations of the WSR
e-value, ordered threshold tracks, fixed-sequence stopping, and per-track
multiplicity allocation.

\paragraph{Evaluation.}
Evaluation metrics include nMAE, Spearman correlation, weighted F1, QWK,
balanced accuracy, coverage, certification success rate, violation counts,
and exact Clopper--Pearson intervals.

The reference environment uses the frozen Qwen3.5-2B-Instruct snapshot dated
2026-07-29. Dataset-specific prompts, parsing rules, and failure logs are
stored with the corresponding experimental configurations. All scripts read
from frozen configurations; target audit labels are revealed only during
certification and are not used for configuration screening or threshold
ordering.

\end{document}